\documentclass[letterpaper,journal]{IEEEtran}
\usepackage{amsmath,amsfonts}
\usepackage{array}
\ifCLASSOPTIONcompsoc
  \usepackage[caption=false,font=normalsize,labelfont=sf,textfont=sf]{subfig}
\else
  \usepackage[caption=false,font=footnotesize]{subfig}
\fi
\usepackage{textcomp}
\usepackage{stfloats}
\usepackage{url}
\usepackage{verbatim}
\usepackage{graphicx}
\usepackage{cite}
\usepackage{titletoc}
\usepackage{microtype}
\usepackage{booktabs} 
\usepackage{bm}
\usepackage{tabularx}
\usepackage{multirow}
\usepackage{makecell}
\usepackage{diagbox}
\usepackage{bigstrut}
\usepackage{float}
\usepackage{algorithm}
\usepackage{algpseudocode}

\usepackage{amssymb}
\usepackage{mathtools}
\usepackage{amsthm}
\usepackage{tcolorbox}
\usepackage{hyperref}

\theoremstyle{plain}
\newtheorem{theorem}{Theorem}[section]

\theoremstyle{definition}
\newtheorem{definition}[theorem]{Definition}

\theoremstyle{remark}
\newtheorem{remark}[theorem]{Remark}

\begin{document}

\title{Improving Plasticity in Continual Reinforcement Learning via Orthogonal Equivalence Transformation}

\author{Guodong Zheng\textsuperscript{\rm 1},
        Qiyang Zhou\textsuperscript{\rm 1},
        Enneng Yang\textsuperscript{\rm 1},
        Sijie Yang\textsuperscript{\rm 1},
        Yihan Chen\textsuperscript{\rm 2},
        Yan Sun\textsuperscript{\rm 3},
        Peng Wang\textsuperscript{\rm 1},\\
        Xiaochun Cao\textsuperscript{\rm 1},
        Li Shen\textsuperscript{\rm 1}
        
\thanks{\textsuperscript{\rm 1}Guodong Zheng, Qiyang Zhou, Enneng Yang, Sijie Yang, Peng Wang, Xiaochun Cao and Li Shen are with the School of Cyber Science and Technology, Shenzhen Campus of Sun Yat-sen University, Shenzhen, China.
(E-mail: zhenggd3@mail.sysu.edu.cn; zhouqy53@mail2.sysu.edu.cn; ennengyang@gmail.com; yangsj26@mail2.sysu.edu.cn; wangp389@mail.sysu.edu.cn; caoxiaochun@mail.sysu.edu.cn; mathshenli@gmail.com).}
\thanks{\textsuperscript{\rm 2}Yihan Chen is with the School of Mathematical Sciences, University of Science and Technology of China, Hefei, China (Email: cyh2020@mail.ustc.edu.cn).}
\thanks{\textsuperscript{\rm 3}Yan Sun is with the College of Computing and Data Science and the Generative AI Lab at Nanyang Technological University, Singapore. (Email: sun.yan.95@outlook.com))}}%

\markboth{Journal of \LaTeX\ Class Files,~Vol.~X, No.~X, XXX~XXX}%
{Shell \MakeLowercase{\textit{et al.}}: A Sample Article Using IEEEtran.cls for IEEE Journals}


\maketitle

\begin{abstract}
In continual reinforcement learning (CRL), an agent's ability to learn new tasks can gradually decline as training progresses, a phenomenon known as loss of plasticity. Recent studies have explored orthogonal regularization to mitigate this decline. However, our analysis of several such methods reveals a trade-off between enforcing orthogonality in the weight matrices and adapting to new tasks. We also find that (1)~regularization can preserve plasticity even when the target singular values come from a randomly initialized matrix and (2)~keeping update magnitudes consistent across hidden layers can improve performance. Motivated by these observations, we propose COET, a framework for CRL based on orthogonal equivalence transformations.  Concretely, COET applies orthogonal transformations to both sides of each hidden weight matrix, preserving its initial singular values without adding a spectral penalty to the task loss. We construct these transformations using the exponential map, the Cayley transform, or the polar retraction. To reduce computational cost, we present efficient approximations to all three maps and derive their local error bounds under a common budget of matrix multiplications. We also incorporate a consistent update rule that to keep weight updates comparable in magnitude. Finally, we conduct experiments on MetaWorld, the DeepMind Control Suite, and Procgen to evaluate COET's ability to preserve plasticity.
\end{abstract}


\section{Introduction}
In continual reinforcement learning (CRL), an agent is required to learn a sequence of tasks and continually adapt its policy to accommodate potential changes in the reward function and transition dynamics~\cite{khetarpal2022towards,abel2023definition}.To adapt to new tasks as they arise~\cite{zhouanti}, the agent must be able to efficiently acquire new knowledge and skills from experience, a capacity referred to as \emph{plasticity}~\cite{lyle2023understanding}. However, as training progresses, deep reinforcement learning agents may gradually lose this capacity, a phenomenon known as \emph{loss of plasticity}~\cite{dohare2024loss,abbas2023loss}. Even an agent that learns its initial tasks efficiently may experience a gradual decline in both learning efficiency and attainable performance on subsequent tasks. In some cases, given the same training budget, an agent with extensive prior training may even perform worse on subsequent tasks than an agent trained from scratch~\cite{abbas2023loss}.

To address this problem, researchers have proposed a range of methods, which we group into two broad categories. \emph{Regularization methods} add penalties to the task loss to encourage orthogonality among the rows or columns of a weight matrix~\cite{chung2024parseval,rosseau2026preserving}, control its largest singular value~\cite{lewandowski2025learning}, or keep the network parameters close to their initial values~\cite{pmlr-v274-kumar25a}. \emph{Resetting methods} periodically reinitialize neurons with low activity~\cite{sokar2023dormant} or low utility~\cite{dohare2024loss}. A softer form of resetting shrinks the weights and adds random perturbations~\cite{ash2020warm}.

Among these approaches, we focus on orthogonal regularization, which encourages the rows or columns of a weight matrix to be mutually orthogonal. To investigate how orthogonality helps preserve plasticity, we revisit three methods, namely Parseval regularization~\cite{chung2024parseval}, isometry regularization~\cite{rosseau2026preserving}, and double soft orthogonality (DSO) regularization~\cite{NEURIPS2018_bf424cb7}. We find that stronger regularization brings weight matrices closer to orthogonality but can hinder adaptation to new tasks. This suggests a trade-off between maintaining orthogonality and fitting the current task. To test whether orthogonality is necessary, we introduce a regularizer that targets the singular values of a fixed, randomly initialized matrix and find that it preserves plasticity better than all three orthogonal regularizers. We also observe that update magnitudes vary substantially across hidden layers. We therefore apply the consistent update principle~\cite{liu2025muon,shi2026pion} to these methods by scaling the updates of individual hidden layers to a common target RMS. We find that consistent updates improve plasticity for all three methods at every regularization strength tested.

Motivated by these observations, we propose \textbf{COET}, a framework for CRL based on orthogonal equivalence transformations~\cite{qiu2025reparameterized,qiu2026poetx,shi2026pion}. At each optimization step, COET updates each hidden weight matrix $W$ through a pair of orthogonal transformations $W\leftarrow RWP$, allowing its left and right singular vectors to adapt to the current task while preserving its initial singular values. This eliminates the need for an additional spectral penalty in the training objective. Since the initial spectrum is preserved across tasks, we investigate how the choice of initialization affects the directions in which the weights can move during training. Our theoretical analysis shows that weight matrices with equal singular values admit fewer independent update directions than those with distinct singular values, which may limit the network's ability to adapt to new tasks. To examine how the initial spectrum affects plasticity in practice, we compare eight initialization strategies.

To construct the orthogonal transformations, we consider the exponential map, the Cayley transform, and the polar retraction. Although these maps can produce different weight updates for the same step size, they share the same first-order approximation. We exploit this property to extend the consistent update rule to all three COET variants by adjusting the step size separately for each hidden layer.
To reduce the computational cost of orthogonal updates, we approximate the three maps using a Taylor polynomial, a truncated Neumann series, and Newton--Schulz iteration, respectively. For the polar retraction, we derive a numerically stable Newton--Schulz iteration that requires no initial normalization and substantially reduces spectral drift during training. We further establish local error bounds for all three approximations under a common budget of matrix multiplications and empirically examine how approximation accuracy affects spectral preservation and plasticity. Finally, we evaluate COET on three benchmarks, namely MetaWorld, the DeepMind Control Suite, and Procgen.

Our main contributions are summarized as follows:
\begin{itemize}
    \item We identify a trade-off between enforcing weight orthogonality and adapting to new tasks in CRL. We further find that regularizing singular values toward those of a fixed random matrix preserves plasticity better than the three orthogonal regularizers we evaluate, and that consistent updates improve the performance of most plasticity-preserving methods tested.

    \item Motivated by these findings, we propose \textbf{COET}, a framework that combines orthogonal equivalence transformations with consistent updates to preserve plasticity in CRL without introducing an additional regularization term. We develop three variants based on the exponential map, the Cayley transform, and the polar retraction.

    \item We develop efficient approximations for the three  variants using Taylor polynomials, truncated Neumann series, and a numerically stable Newton--Schulz iteration without initial normalization, respectively, and derive their local error bounds under the same matrix multiplication budget.

    \item We theoretically analyze how initialization affects the directions in which COET can update the weights during training. We quantify how repeated nonzero singular values reduce the number of independent update directions and empirically compare eight initialization strategies to examine how the initial spectrum affects plasticity in CRL.
\end{itemize}
\section{Related Work}
\noindent\textbf{Mitigating plasticity loss in continual learning.} Existing approaches to mitigating plasticity loss fall into two main categories, namely regularization and parameter resetting. Regularization methods add penalties to the training objective to constrain the model parameters or the spectra of weight matrices. For example, L2-init~\cite{pmlr-v274-kumar25a} penalizes deviations from the parameters used to initialize the network for the first task. Parseval regularization~\cite{chung2024parseval} and isometry regularization~\cite{rosseau2026preserving} encourage all singular values of a weight matrix to approach a prescribed value, whereas spectral regularization~\cite{lewandowski2025learning} encourages the largest singular value to approach one. Resetting methods reinitialize selected neurons or parameters during training to maintain the network's ability to learn new tasks. ReDo~\cite{sokar2023dormant} periodically recycles dormant neurons, while continual backpropagation (CBP)~\cite{dohare2024loss} reinitializes units with low utility. Shrink and Perturb~\cite{ash2020warm} can be viewed as a soft reset because it scales down the weights and adds random noise. Other approaches to preserving plasticity draw on analyses of the neural tangent kernel (NTK)~\cite{pmlr-v267-tang25g,zheng2026understanding,pmlr-v306-luo26ah} or modify the activation functions~\cite{abbas2023loss,lillo2026activation}. A related line of work addresses the stability--plasticity trade-off~\cite{zhouhtac} through null-space gradient projection~\cite{kong2022balancing}, auxiliary networks~\cite{kim2023achieving}, continual model merging~\cite{NEURIPS2025_37d9f191}, and gradient updates based on polar factors~\cite{zheng2026plasticity}.

\noindent\textbf{Orthogonal equivalence transformations.} Orthogonal equivalence transformations (OETs) have recently been explored for training large language models. POET~\cite{qiu2025reparameterized} reparameterizes a weight matrix using two learnable orthogonal matrices and a fixed randomly initialized matrix. POET-X~\cite{qiu2026poetx} further improves the scalability of this parameterization. More recently, Pion~\cite{shi2026pion} incorporates OETs directly into the optimizer through bilateral exponential updates with RMS scaling. Our work investigates how preserving the initial singular values affects plasticity as an agent learns successive tasks in CRL. We theoretically analyze how the initial spectrum constrains the available weight update directions and examine the effect of maintaining consistent update magnitudes across layers while controlling for the overall update magnitude. We further formulate COET using the exponential map, the Cayley transform, and the polar retraction, derive local approximation error bounds under the same matrix multiplication budget, and develop a numerically stable Newton--Schulz iteration without initial normalization.
\section{Preliminary}

\noindent\textbf{Continual reinforcement learning.} We consider an ordered sequence of $T$ tasks $\{\mathcal{M}_t\}_{t=0}^{T-1}$. Each task is modeled as a Markov decision process $\mathcal{M}_t=\langle\mathcal{S},\mathcal{A},p_t,r_t,\rho_t,\gamma\rangle$, where $\mathcal{S}$ and $\mathcal{A}$ are the shared state and action spaces, $p_t$ is the transition kernel, $r_t$ is the reward function, $\rho_t$ is the initial state distribution, and $\gamma\in[0,1)$ is the discount factor. The transition dynamics, reward function, and initial state distribution may change across tasks. We assume that task boundaries are known and that the agent interacts with only one task at a time. For a policy $\pi_\theta$, its expected discounted return on task $t$ is
$J_t(\theta)
    =
    \mathbb{E}_{\tau\sim(\pi_\theta,\mathcal{M}_t)}
    \left[
        \sum_{h=0}^{\infty}
        \gamma^h r_t(x_h,a_h)
    \right]$, 
where $\tau=(x_0,a_0,x_1,a_1,\ldots)$ denotes a trajectory generated by $\pi_\theta$ in $\mathcal{M}_t$, with $x_0\sim\rho_t$.

\noindent\textbf{Plasticity metric.} We use the area under the learning curve (AUC) to quantify the plasticity of an agent, i.e., its ability to learn continual tasks throughout CRL. Let $s_i$ denote the number of environment steps at the $i$-th measurement and $J_i$ denote the corresponding performance. Given $K$ measurements, we compute the AUC using the trapezoidal rule,
\begin{equation}
    \mathrm{AUC}
    = \sum_{i=1}^{K-1}
    \frac{J_i + J_{i+1}}{2}
    (s_{i+1}-s_i).
\end{equation}
Unlike final performance, AUC captures performance throughout the learning process, reflecting both learning efficiency and attainable performance. Under identical task sequences and training budgets, higher AUC on subsequent tasks indicates a better ability to retain plasticity throughout CRL. 

\noindent\textbf{Mathematical notation.} For each task $t$, let $W_t\in\mathbb{R}^{d_{\mathrm{out}}\times d_{\mathrm{in}}}$ and $b_t\in\mathbb{R}^{d_{\mathrm{out}}}$ denote the weight matrix and bias of a layer. We write $\sigma_i(A)$ for the $i$th singular value of a matrix $A$, $\sigma_{\max}(A)$ for its largest singular value, $\exp(A)$ for its matrix exponential, $I_m$ for the $m\times m$ identity matrix, and $\lVert\cdot\rVert_F$ for the Frobenius norm. We measure the magnitude of a weight matrix by the root mean square (RMS) of its entries:
\begin{equation}
    \operatorname{RMS}(W_t)
    = \frac{\lVert W_t\rVert_F}{\sqrt{d_{\mathrm{out}}\,d_{\mathrm{in}}}}.
\end{equation}
Let $\mathrm{SO}(d)=\{Q\in\mathbb{R}^{d\times d}\mid Q^\top Q=I_d,\ \det(Q)=1\}$ denote the special orthogonal group, where $\det(\cdot)$ denotes the determinant. Its tangent space at the identity matrix $I_d$ is the Lie algebra $\mathfrak{so}(d)=\{S\in\mathbb{R}^{d\times d}\mid S^\top=-S\}$.
\begin{figure*}
    \centering
    
    \subfloat{\includegraphics[width=0.95\textwidth]{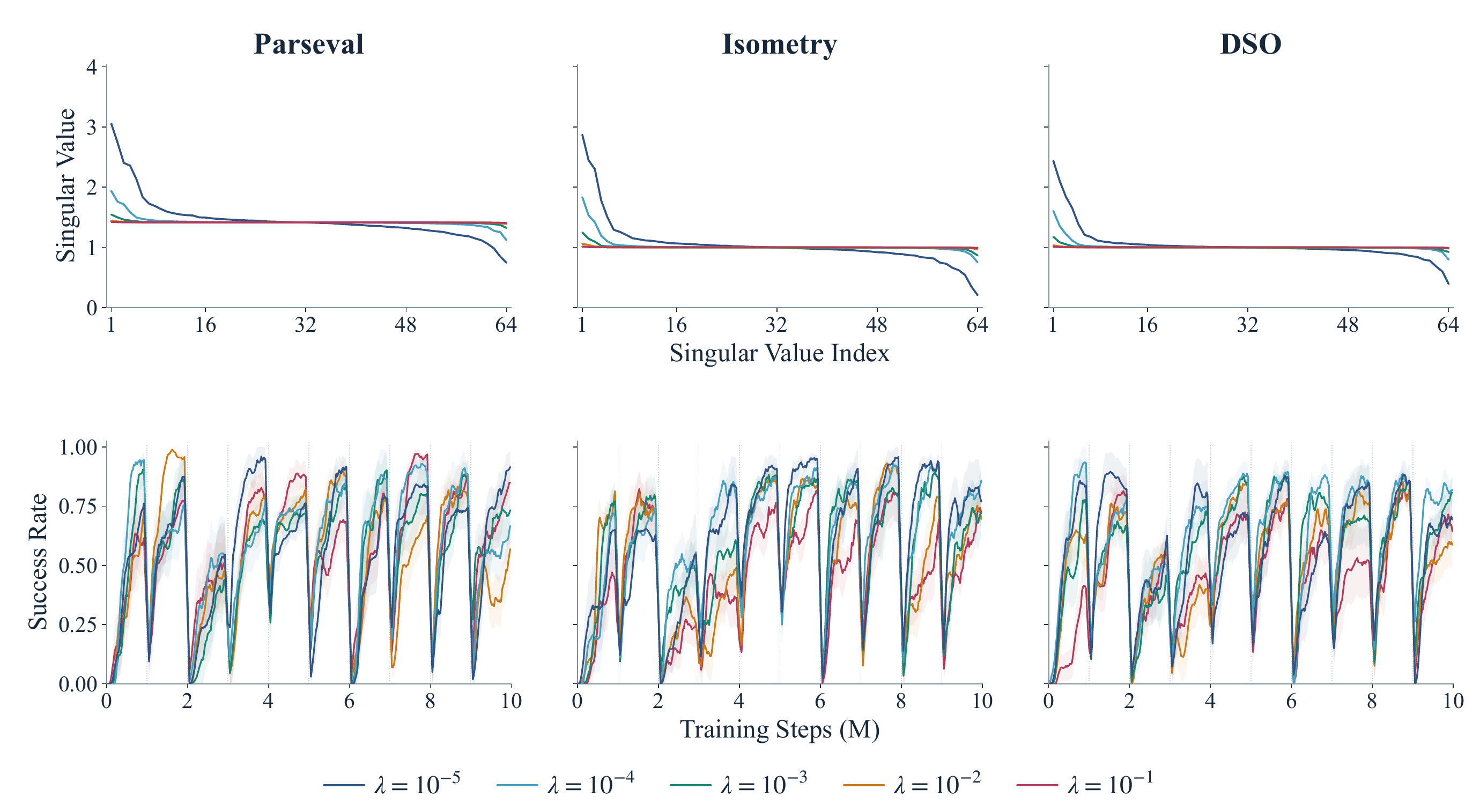}}
  \caption{Effect of regularization strength $\lambda$ on singular values and task performance for three orthogonal regularization methods on MetaWorld. The top row shows the singular value spectra of the learned weight matrices. The bottom row shows the agent's success rate throughout training. }
\label{fig:spectrum-success}
\end{figure*}

\section{Rethinking Orthogonal Regularization}
\label{sec:orthogonal-reg}

Orthogonal regularization has been used to preserve the ability of neural networks to learn new tasks~\cite{chung2024parseval,rosseau2026preserving}. We examine three penalties that encourage the singular values of each regularized weight matrix to approach a common value.

\noindent\textbf{Parseval regularization.} For a weight matrix $W_t \in \mathbb{R}^{d_{\mathrm{out}} \times d_{\mathrm{in}}}$, the Parseval penalty measures how far its row Gram matrix deviates from a scaled identity~\cite{chung2024parseval},
\begin{equation}
    \label{eq:parseval-regularization}
    \mathcal{R}_{\mathrm{parseval}}(W_t)
    = \left\lVert W_t W_t^\top - s I_{d_{\mathrm{out}}} \right\rVert_F^2,
\end{equation}
where $s>0$ is the target squared norm of each row. When $d_{\mathrm{out}} \leq d_{\mathrm{in}}$, the penalty vanishes exactly when the rows are mutually orthogonal and each has norm $\sqrt{s}$. In this case, all $d_{\mathrm{out}}$ singular values equal $\sqrt{s}$.

\noindent\textbf{Isometry regularization.} Isometry regularization~\cite{rosseau2026preserving} encourages
the columns or rows of a weight matrix to be orthonormal,
depending on its dimensions. It takes the form
\begin{equation}
    \label{eq:isometry-regularization}
    \mathcal{R}_{\mathrm{iso}}(W_t)
    =
    \begin{cases}
        \left\lVert W_t^\top W_t-I_{d_{\mathrm{in}}}\right\rVert_F^2,
        & d_{\mathrm{out}} \geq d_{\mathrm{in}}, \\[2pt]
        \left\lVert W_t W_t^\top-I_{d_{\mathrm{out}}}\right\rVert_F^2,
        & d_{\mathrm{out}} < d_{\mathrm{in}}.
    \end{cases}
\end{equation}
The first case encourages orthonormal columns, and the second
encourages orthonormal rows. In both cases, the target singular
values of the weight matrix are all equal to one.

\noindent\textbf{Double soft orthogonality regularization.} We also consider double soft orthogonality (DSO), originally proposed for training convolutional networks~\cite{NEURIPS2018_bf424cb7}. DSO combines the row and column Gram penalties in a single objective,
\begin{equation}
    \label{eq:dso-regularization}
        \mathcal{R}_{\mathrm{dso}}(W_t)
        =\left\lVert W_t^\top W_t-I_{d_{\mathrm{in}}}\right\rVert_F^2 + \left\lVert W_t W_t^\top-I_{d_{\mathrm{out}}}\right\rVert_F^2.
\end{equation}

\subsection{How do regularization strength and spectral targets affect plasticity?}\label{sec:strength-spectral}

We first examine how regularization strength affects plasticity in CRL. A larger coefficient $\lambda$ gives the spectral penalty greater weight relative to the task loss. For orthogonal regularization, this encourages the rows or columns of the weight matrix to remain nearly orthogonal during training. We train PPO on MetaWorld~\cite{yu2020meta} with $\lambda$ ranging from $10^{-5}$ to $10^{-1}$. Further training details are provided in Section~\ref{sec:metaworld_setup}.

Fig.~\ref{fig:spectrum-success} shows two trends as $\lambda$ increases. First, the singular values targeted by each regularizer move closer to their prescribed values. Second, all three methods achieve a lower AUC at $\lambda=10^{-1}$ than at $\lambda=10^{-4}$, even though their spectra are closer to the target at the stronger setting.

\textbf{Discussion.} Our preliminary results show that stronger regularization brings the targeted singular values closer to their prescribed values, but PPO tends to experience larger drops in success rate or recover more slowly after task changes. These results suggest a tradeoff between enforcing orthogonality and adapting to the current task. A stronger penalty keeps the spectrum closer to its target, but it may also restrict changes in the weights that help the agent fit a new task. As long as the orthogonal penalty is part of the training loss, we must choose how much weight to give it relative to the task objective.

\begin{tcolorbox}
\textbf{Question 1.}
Can we make desirable spectral properties intrinsic to the
model so that training can focus solely on fitting the
current task?
\end{tcolorbox}

\begin{figure*}[t]
    \centering
    \subfloat{\includegraphics[width=0.95\textwidth]{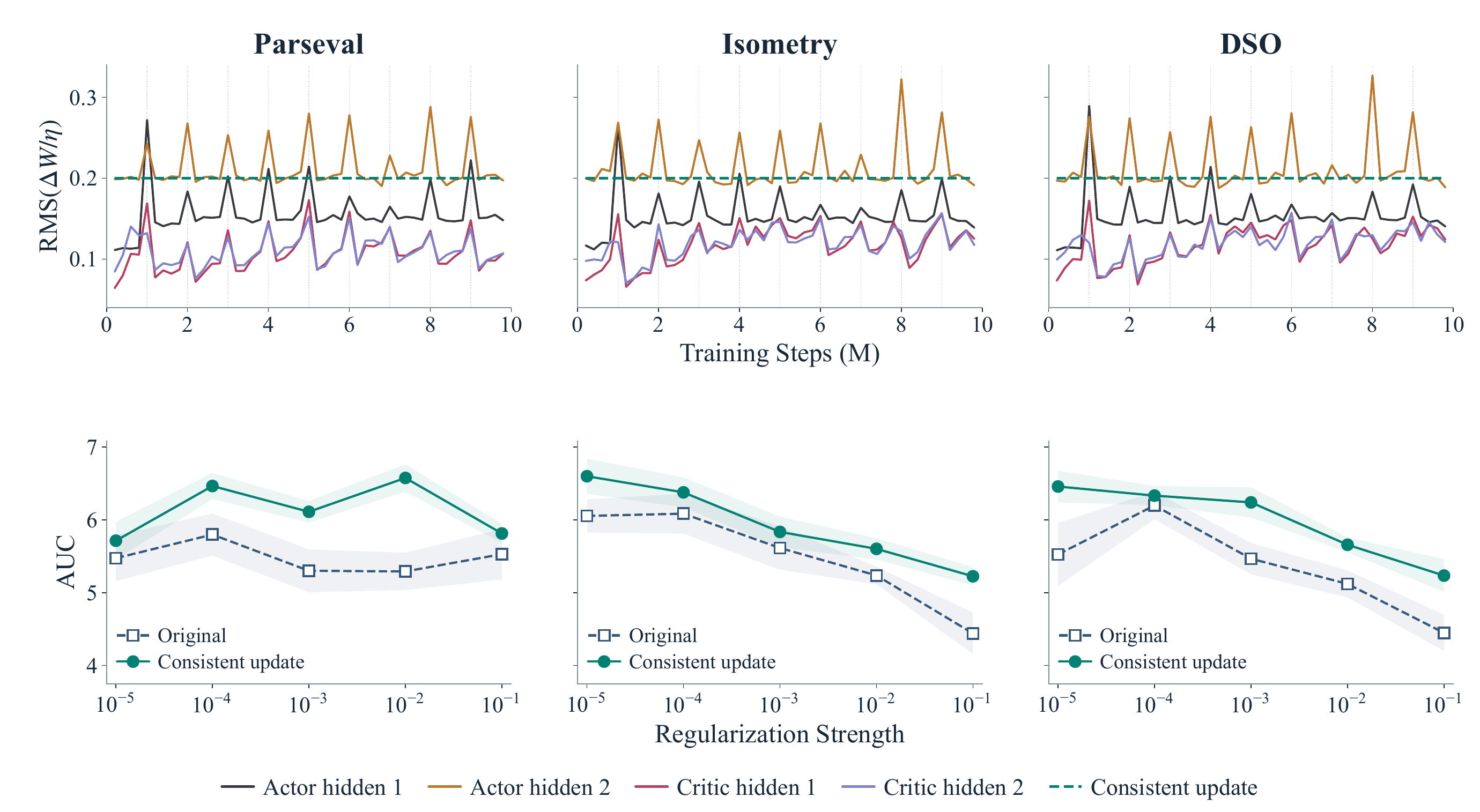}}
    \caption{Effect of consistent updates under orthogonal regularization on MetaWorld. The top row shows $\operatorname{RMS}(\Delta W/\eta)$ across hidden layers. Solid lines represent standard Adam updates, and the dashed line represents Adam with consistent updates. The bottom row compares AUC with and without consistent updates across different regularization strengths.}
\label{fig:consistent_update}
\end{figure*}

Under the original update, all three methods achieve their highest AUC at $\lambda=10^{-4}$, where their singular value spectra remain nonflat, as shown in Figs.~\ref{fig:spectrum-success} and~\ref{fig:consistent_update}. This observation led us to investigate \textit{whether a nonflat target spectrum could also help preserve plasticity}. For each weight matrix $W_t$, we draw a random reference matrix $R$ of the same dimensions using one of the initialization schemes described in Section~\ref{sec: initialization strategy}, excluding orthogonal initialization. We keep $R$ fixed throughout training and define the resulting penalty as
\begin{equation}
    \label{eq:random-spectrum}
    \mathcal{R}_{\mathrm{random}}(W_t)
    = \sum_{i=1}^{r} \left(\sigma_i(W_t)^2-\sigma_i(R)^2\right)^2,
\end{equation}
where $r=\min(d_{\mathrm{in}},d_{\mathrm{out}})$ and the singular values of both $W_t$ and $R$ are ordered from largest to smallest.

\begin{figure}[htbp]
    \centering
    \begin{subfloat}
        \centering
        \includegraphics[width=\linewidth]{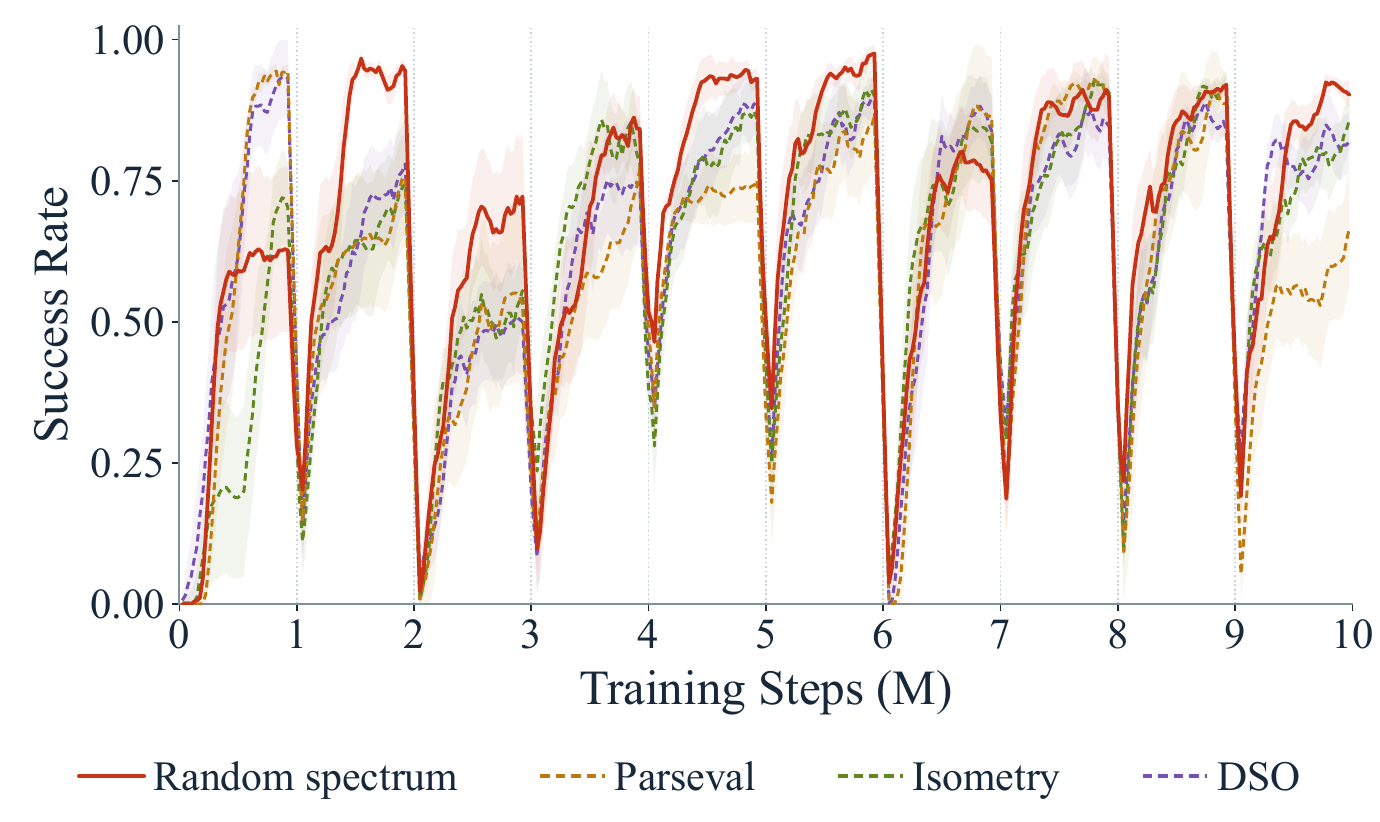}
    \end{subfloat}
    
    \caption{Learning curves for random spectrum, Parseval, isometry, and DSO regularization on MetaWorld.}
\label{fig:random-spectrum}
\end{figure}

Fig.~\ref{fig:random-spectrum} reports the highest AUC for each method across the regularization strengths and initialization strategies. Regularization toward a random target spectrum achieves a higher AUC than all three spectral regularization baselines. This result supports the following observation.

\begin{tcolorbox}
\textbf{Observation 1.} A regularizer can preserve plasticity without targeting weight orthogonality.
\label{sec:ob1}
\end{tcolorbox}

\subsection{Consistent update under orthogonal regularization}

Each of the three orthogonal regularizers uses the same spectral target across layers. However, when the singular value spectra differ substantially across layers, the same regularization strength may lead to updates of different magnitudes. The following theorem relates the RMS magnitude of the weight update induced by each regularizer to the singular values of the corresponding weight matrix.

\begin{theorem}\label{thm:orthogonal-reg-update}
Let $W\in\mathbb{R}^{m\times n}$ be a weight matrix with singular values $\sigma_1,\ldots,\sigma_r$, where $r=\min(m,n)$. Let $\lambda\geq 0$ be the regularization coefficient and $\eta>0$ the learning rate. For each regularizer $\mathcal{R}$ defined in Eqs.~\eqref{eq:parseval-regularization}--\eqref{eq:dso-regularization}, let $\Delta W_{\mathcal R}=-\eta\lambda\nabla_W\mathcal R(W)$ denote the weight update induced by the regularization term alone under gradient descent. Then,
\begin{equation}
\label{eq:orthogonal-reg-update-rms}
\operatorname{RMS}(\Delta W_{\mathcal R})
=
\frac{4\eta\lambda}{\sqrt{mn}}
\begin{cases}
\displaystyle \left[\sum_{i=1}^{r}\sigma_i^2(\sigma_i^2-s)^2\right]^{1/2},
& \text{Parseval}, \\[9pt]
\displaystyle \left[\sum_{i=1}^{r}\sigma_i^2(\sigma_i^2-1)^2\right]^{1/2},
& \text{Isometry}, \\[9pt]
\displaystyle 2\left[\sum_{i=1}^{r}\sigma_i^2(\sigma_i^2-1)^2\right]^{1/2},
& \text{DSO}.
\end{cases}
\end{equation}
\end{theorem}

\begin{remark}
The proof of Theorem~\ref{thm:orthogonal-reg-update} is given in Appendix~\ref{sec:proof-thm-orth-update}. Theorem~\ref{thm:orthogonal-reg-update} shows that the RMS magnitude of the weight update induced by regularization depends on the singular values of the weight matrix. Consequently, even with the same learning rate and regularization coefficient, differences in singular value spectra across layers can lead to different update magnitudes.
\end{remark}

As shown in Fig.~\ref{fig:consistent_update}, $\operatorname{RMS}(\Delta W/\eta)$ varies across hidden layers, with the largest differences between the two hidden layers of the actor network. The importance of update scale for feature learning has also been highlighted by maximal update parametrization ($\mu$P), which scales weight updates with network width to preserve feature learning as networks grow wider~\cite{yang2023spectral}. More directly, controlling the RMS of matrix updates has been shown to improve training with Muon~\cite{liu2025muon} and Pion~\cite{shi2026pion}. To test \textit{whether maintaining a consistent update scale across hidden layers helps the agent learn new tasks}, we apply the following consistent update rule to Adam. This rule rescales the update of each hidden weight matrix to a common RMS while preserving its direction.

\noindent\textbf{Consistent update.} Let $W_{\ell,t}$ denote the weight matrix of layer $\ell$ at optimizer step $t$. For the regularized objective $\mathcal{L}_{\mathrm{PPO}}+\lambda\mathcal{R}$, let $\widehat{m}_{\ell,t}$ and $\widehat{v}_{\ell,t}$ denote Adam's bias-corrected estimates of the first and second moments of the gradient with respect to $W_{\ell,t}$. The Adam update direction is given by
\begin{equation}
    D_{\ell,t}
    = \frac{\widehat{m}_{\ell,t}}{\sqrt{\widehat{v}_{\ell,t}}+\epsilon_{\mathrm{Adam}}},
\end{equation}
where the square root and division are applied elementwise. We rescale the update of each hidden weight matrix while preserving its direction, yielding
\begin{equation}
\label{eq:consistent-adam-update}
    W_{\ell,t+1} = W_{\ell,t} - \eta_t c\,
    \frac{D_{\ell,t}}{\max\!\left\{\operatorname{RMS}(D_{\ell,t}),\,\epsilon_{\mathrm{RMS}}\right\}},
\end{equation}
where $c>0$ specifies the target RMS of the rescaled update direction and $\epsilon_{\mathrm{RMS}}>0$ is a small constant that prevents division by zero. Whenever $\operatorname{RMS}(D_{\ell,t})\geq\epsilon_{\mathrm{RMS}}$, the update satisfies $\operatorname{RMS}(W_{\ell,t+1}-W_{\ell,t})=c\eta_t$. We apply this rule to the hidden weight matrices of both the actor and the critic. All remaining parameters follow the standard Adam update.

As shown in Fig.~\ref{fig:consistent_update}, Adam with consistent updates achieves a higher AUC than standard Adam at every regularization strength tested for Parseval, Isometry, and DSO regularization. This result supports the following observation.

\begin{tcolorbox}
\textbf{Observation 2.} Consistent updates improve performance under orthogonal regularization.
\label{sec:ob2}
\end{tcolorbox}
\section{Methodology}
\subsection{General Framework}
\label{sec: general frame work}


As discussed in Section~\ref{sec:orthogonal-reg}, orthogonal regularization introduces a trade-off between preserving the desired spectral properties and adapting to the current task. This trade-off motivates \textbf{Question~1}. To address it, we consider a training framework that preserves the initial singular values of each hidden weight matrix by construction throughout CRL, while allowing the left and right singular directions to adapt to new tasks. This allows us to optimize the original task objective without introducing an orthogonality penalty into the loss. We enforce this spectral constraint through OET.

\begin{definition}[Orthogonal equivalence transformation]
\label{def:oet}
For a weight matrix $W\in\mathbb{R}^{d_{\mathrm{out}}\times d_{\mathrm{in}}}$, the orthogonal equivalence transformation used in COET is defined by
\begin{equation}
    \label{eq:oet-definition}
    \operatorname{OET}(W,R,P) := R W P,
\end{equation}
where $R\in\mathrm{SO}(d_{\mathrm{out}})$ and $P\in\mathrm{SO}(d_{\mathrm{in}})$.
\end{definition}

\noindent\textbf{Spectral preservation via OET.} Since orthogonal transformations preserve the orthonormality of the singular vector bases, OET leaves the singular values unchanged. We therefore parameterize each hidden weight matrix as $W=R W_{\mathrm{init}} P$, keeping the initial weight matrix $W_{\mathrm{init}}$ fixed and learning the orthogonal transformations $R$ and $P$. Under this parameterization, the left and right singular directions can adapt to each task while the initial singular values remain unchanged. Spectral preservation is thus guaranteed by construction without introducing an additional penalty into the training objective.

We call this training framework \textbf{C}RL via \textbf{OET} (\textbf{COET}). It consists of two components, namely the initialization strategy and the orthogonal update rule, as detailed below.

\noindent\textbf{Initialization strategy.} We initialize each hidden weight matrix only once, before training on task $0$. For each subsequent task, training starts from the final weights of the preceding task:
\begin{equation}
    \label{eq:oet-task-transition}
    W_0^{(0)}=W_{\mathrm{init}},
    \qquad
    W_t^{(0)}=W_{t-1}^{(S_{t-1})},
    \qquad
    t\geq 1,
\end{equation}
where $W_t^{(s)}$ denotes the weight matrix after $s$ optimization steps on task $t$, and $S_t$ denotes the total number of optimization steps on that task.

\noindent\textbf{Orthogonal update rule.} At each optimization step, we apply an OET to the current weight matrix to obtain
\begin{equation}
    \label{eqn:oet-within-task}
    W_t^{(s+1)}
    =
    R_t^{(s)}W_t^{(s)}P_t^{(s)},
    \qquad
    s=0,\ldots,S_t-1,
\end{equation}
where $R_t^{(s)}$ and $P_t^{(s)}$ are orthogonal update matrices. Combining Eqs.~\eqref{eq:oet-task-transition} and~\eqref{eqn:oet-within-task} gives
\begin{equation}
    \label{eqn:oet-from-initialization}
    \begin{aligned}
        W_t^{(s+1)}
        &=
        \underbrace{R_t^{(s)}\cdots R_t^{(0)}
        R_{t-1}^{(S_{t-1}-1)}\cdots R_0^{(0)}}_{\bar{R}_{t}^{(s)}}
        W_{\mathrm{init}} \\
        &\qquad{}
        \underbrace{P_0^{(0)}\cdots P_{t-1}^{(S_{t-1}-1)}
        P_t^{(0)}\cdots P_t^{(s)}}_{\bar{P}_{t}^{(s)}}.
    \end{aligned}
\end{equation}
Since the product of orthogonal matrices is also orthogonal, $\bar{R}_t^{(s)}$ and $\bar{P}_t^{(s)}$ remain orthogonal throughout training. Thus, after each optimization step, the weight matrix can be expressed as an OET of the initial weight matrix,
\begin{equation}
    W_t^{(s+1)}
    =
    \operatorname{OET}
    \left(
        W_{\mathrm{init}},
        \bar{R}_t^{(s)},
        \bar{P}_t^{(s)}
    \right).
\end{equation}
Consequently, \textit{the initial spectrum is preserved throughout CRL}, as formally stated in Theorem~\ref{thm:oet-spectrum}.

\begin{theorem}
\label{thm:oet-spectrum}
Suppose the weights follow the task transition rule in Eq.~(\ref{eq:oet-task-transition}) and the update rule in Eq.~(\ref{eqn:oet-within-task}). If $R_t^{(s)}$ and $P_t^{(s)}$ are orthogonal at every update, then
\begin{equation}
    \label{eq:oet-spectrum}
    \sigma_i\!\left(W_t^{(s)}\right)
    =
    \sigma_i\!\left(W_{\mathrm{init}}\right),
    \qquad
    i=1,\ldots,\min\{d_{\mathrm{out}},d_{\mathrm{in}}\},
\end{equation}
for every task $t$ and every step $s=0,\ldots,S_t$.
\end{theorem}

\begin{remark}
The proof is provided in Appendix~\ref{sec:proof-oet-spec}. Theorem~\ref{thm:oet-spectrum} establishes that COET preserves the initial singular values throughout CRL. The task loss alone guides the adaptation of the left and right singular directions, eliminating the need for an additional spectral penalty or its associated regularization coefficient. COET therefore addresses \textbf{Question~1} by making spectral preservation intrinsic to the update rule.
\end{remark}

In this section, we present COET, a general framework that
decouples spectral preservation from task fitting.
We then instantiate COET by specifying the initialization
strategy in Section~\ref{sec: initialization strategy}
and the orthogonal update rule in
Section~\ref{sec: update rule}.

\subsection{Initialization Strategy}\label{sec: initialization strategy}
In the framework described in Section~\ref{sec: general frame work}, we initialize each hidden weight matrix only once, before training on task $0$. Since orthogonal updates leave the singular values unchanged, this choice determines the spectrum that COET preserves throughout the task sequence.

\begin{figure}[t]
    \centering
    \includegraphics[width=\linewidth]{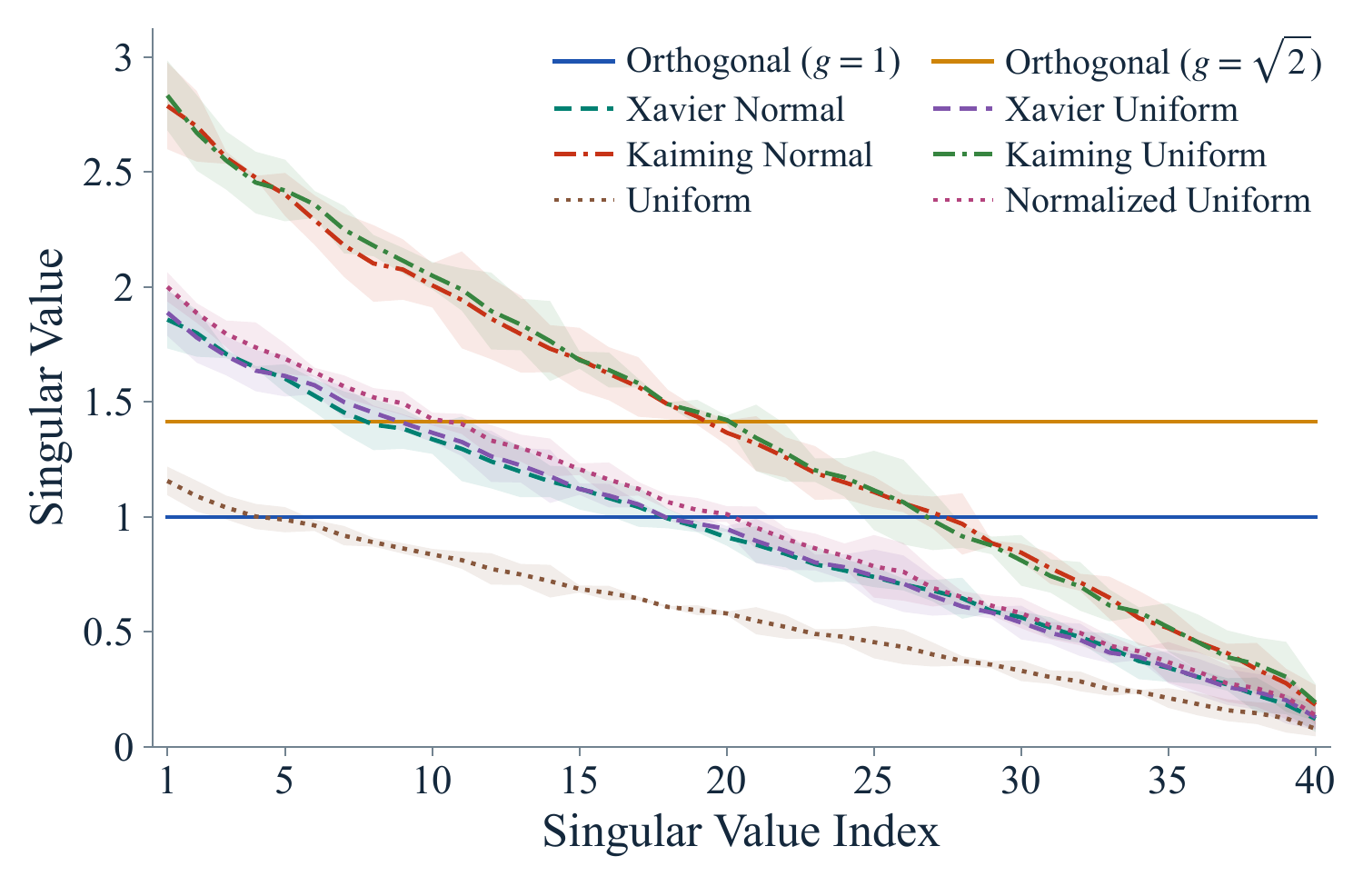}
    \caption{Singular value spectra of a $50\times40$ weight matrix under eight initialization strategies, averaged over three random seeds.}
    \label{fig:initialization_spectra}
\end{figure}

\noindent\textbf{Initialization methods.} We divide the eight initialization strategies shown in Fig.~\ref{fig:initialization_spectra} into two groups based on the shape of the initial singular value spectrum.

\noindent\textit{Flat spectrum.} Orthogonal initialization~\cite{DBLP:journals/corr/SaxeMG13} sets all singular values to the same gain $g>0$. We consider $g=1$ and $g=\sqrt{2}$, the latter matching the gain used for hidden layers in the CleanRL implementation of PPO~\cite{huang2022cleanrl}.

\noindent\textit{Nonflat spectrum.} The other six strategies typically produce a range of singular values within each weight matrix. These include the normal and uniform variants of Xavier initialization~\cite{glorot2010understanding} and Kaiming initialization~\cite{he2015delving}, as well as uniform initialization with and without row normalization. Appendix~\ref{app:initialization methods} gives the sampling and scaling rules for each strategy.

\begin{remark}\label{rem:relation-par+iso}
Both isometry and Parseval regularization encourage a flat singular value spectrum. By Theorem~\ref{thm:oet-spectrum}, if we initialize $W$ orthogonally with gain $g$, all its singular values remain equal to $g$ under COET updates. Choosing $g=1$ therefore gives $\mathcal{R}_{\mathrm{iso}}(W)=0$ throughout training. When $d_{\mathrm{out}}\leq d_{\mathrm{in}}$, choosing $g=\sqrt{s}$ gives $WW^\top=sI_{d_{\mathrm{out}}}$ and hence $\mathcal{R}_{\mathrm{Parseval}}(W)=0$. With any of the other six initialization strategies, the same update rule preserves the resulting nonflat spectrum. Thus, \textit{COET can preserve either a flat or a nonflat spectrum without adding a spectral penalty to the task loss.}
\end{remark}

\subsection{Orthogonal Update Rule} \label{sec: update rule}

In Section~\ref{sec: initialization strategy}, we presented several initialization strategies that yield either a flat or a nonflat singular value spectrum. We now turn to the second component of COET, namely the orthogonal update rule, and describe how to construct the orthogonal transformations $R$ and $P$.

To construct $R$ and $P$, we first derive two skew-symmetric generators from the current weight matrix $W\in\mathbb{R}^{m\times n}$ and its task gradient $G$. They are given by
\begin{equation}
    \label{eq:coet-generators}
    S_L = GW^\top - WG^\top,
    \qquad
    S_R = W^\top G - G^\top W.
\end{equation}
By construction, $S_L\in\mathfrak{so}(m)$ and $S_R\in\mathfrak{so}(n)$.

We then consider three ways to construct the orthogonal transformations $R$ and $P$ from $S_L$ and $S_R$, namely the exponential map, the Cayley transform, and the polar retraction.

\noindent\textbf{Exponential map.} Given $S\in\mathfrak{so}(d)$, the matrix exponential defines a curve $Q(\tau)=\exp(-\tau S)$ in $\mathrm{SO}(d)$ that starts at $I_d$ with initial velocity $-S$~\cite{lezcano2019cheap}. Taking a step of size $\eta$ along this curve gives the rotation $\exp(-\eta S)$. Applying this construction to $S_L$ and $S_R$ yields the exponential update used in Pion~\cite{shi2026pion},
\begin{equation}
    W^{(t+1)} = \exp(-\eta S_L)\,W^{(t)}\,\exp(-\eta S_R).
\end{equation}

\noindent\textbf{Cayley transform.} Given $S\in\mathfrak{so}(d)$, the Cayley transform defines another curve in $\mathrm{SO}(d)$~\cite{wen2013feasible},
\begin{equation}
    \Phi_{\mathrm{cay}}(-\tau S)
    := \left(I_d+\frac{\tau}{2}S\right)^{-1}
       \left(I_d-\frac{\tau}{2}S\right).
\end{equation}
This curve also starts at $I_d$ with initial velocity $-S$. Taking a step of size $\eta$ along the corresponding Cayley curves for $S_L$ and $S_R$ gives the COET update
\begin{equation}
    W^{(t+1)} = \Phi_{\mathrm{cay}}(-\eta S_L)\,W^{(t)}\,\Phi_{\mathrm{cay}}(-\eta S_R).
\end{equation}

\noindent\textbf{Polar retraction.} Given $S\in\mathfrak{so}(d)$, we first take a step of size $\eta$ from $I_d$ along the tangent direction $-S$, obtaining $I_d-\eta S$ in the ambient matrix space. We then project $I_d-\eta S$ back onto $\mathrm{SO}(d)$ by taking its orthogonal polar factor~\cite{absil2012projection},
\begin{equation}
    \Phi_{\mathrm{pol}}(-\eta S)
    := \operatorname{polar}(I_d-\eta S)
    = (I_d-\eta S)(I_d-\eta^2 S^2)^{-1/2}.
\end{equation}
Applying the polar retraction then yields the COET update
\begin{equation}
    W^{(t+1)} = \Phi_{\mathrm{pol}}(-\eta S_L)\,W^{(t)}\,\Phi_{\mathrm{pol}}(-\eta S_R).
\end{equation}

\begin{remark}\label{rem:comparison-three-maps}
All three maps produce orthogonal left and right factors, so the resulting COET updates preserve the singular values of $W$. The exponential and Cayley maps trace different rotation curves in $\mathrm{SO}(d)$. The polar retraction first takes a step from $I_d$ along the tangent direction $-S$ in the ambient matrix space and then projects $I_d-\eta S$ back onto $\mathrm{SO}(d)$. Despite their different constructions, \textit{all three curves start at $I_d$ with the same initial velocity $-S$, yet they can rotate through different angles for the same step size $\eta$.} To see this, consider a single rotation plane of $S$. Let $\omega$ denote the angular speed of the exponential curve in this plane. The exponential map therefore rotates through an angle $\theta=\eta\omega$. For the same step, the Cayley and polar maps rotate through $2\arctan(\theta/2)$ and $\arctan(\theta)$, respectively. Thus, for the same weight matrix $W$, gradient $G$, and step size $\eta$, the three maps can yield different weight updates even when evaluated exactly.
\end{remark}

Motivated by \textbf{Observation~2}, we apply the consistent update principle to all three COET maps. Our goal is to keep $\operatorname{RMS}(\Delta W/\eta)$ close to a common target $c$ across all hidden layers. For the exponential map, the  update satisfies $\Delta W/\eta \approx -(S_LW^{(t)}+W^{(t)}S_R)$ to first order. The same approximation holds for the Cayley and polar maps because all three have the same derivative at the origin. We therefore rescale the two generators by a shared factor $\alpha_t$. For any $\Phi\in\{\exp,\Phi_{\mathrm{cay}},\Phi_{\mathrm{pol}}\}$, the resulting update is
\begin{equation}\label{eqn:coet-rms-w.o.}
\begin{aligned}
    W^{(t+1)}
    &= \Phi(-\eta\alpha_t S_L)\,W^{(t)}\,\Phi(-\eta\alpha_t S_R), \\
    \alpha_t
    &= \frac{c\sqrt{mn}}{\lVert S_LW^{(t)}+W^{(t)}S_R\rVert_F+\epsilon},
\end{aligned}
\end{equation}
where $\epsilon>0$ ensures numerical stability.

While $\alpha_t$ controls the magnitude of the first-order update, it does not change its direction. Since $S_L$ and $S_R$ are constructed from the same gradient $G$, it remains unclear whether COET can explore all directions allowed by the singular value constraint. To investigate this, let $\mathcal{D}(W)$ denote the space of all $S_LW+WS_R$ obtained by varying $G$ in Eq.~\eqref{eq:coet-generators}.

\begin{theorem}\label{thm:update-dimension}
Let $W\in\mathbb{R}^{m\times n}$ have rank $r$, and let $k_1,\ldots,k_q$ be the multiplicities of its distinct nonzero singular values. Then $\mathcal{D}(W)$ coincides with the tangent space at $W$ of the manifold of matrices with the same singular values as $W$, and
\begin{equation}
\label{eq:update-dimension}
    \dim\mathcal{D}(W)
    =r(m+n-r-1)-\sum_{i=1}^{q}\frac{k_i(k_i-1)}{2}.
\end{equation}
\end{theorem}

\begin{remark}\label{rem:update-dimension}
The proof is provided in Appendix~\ref{app:proof-update-dimension}. Theorem~\ref{thm:update-dimension} shows that each pair of equal nonzero singular values reduces the dimension of the update space by one. For a full-rank matrix $W\in\mathbb{R}^{m\times n}$ with $r=\min(m,n)$, we have
\begin{equation}
    \dim\mathcal{D}(W)=
    \begin{cases}
        mn-\frac{r(r+1)}{2}, & \text{equal singular values},\\[5pt]
        mn-r, & \text{distinct singular values}.
    \end{cases}
\end{equation}
Thus, a weight matrix with distinct singular values admits $r(r-1)/2$ more independent update directions than one with equal singular values. As discussed in Section~\ref{sec: initialization strategy} and illustrated in Fig.~\ref{fig:initialization_spectra}, orthogonal initialization produces a flat spectrum, whereas the other six initialization strategies produce nonflat spectra with distinct singular values almost surely. Previous studies have linked a loss of diversity in gradient directions to reduced plasticity~\cite{lewandowski2025learning,zheng2026plasticity}. Under COET, initialization with a nonflat spectrum may therefore help preserve plasticity by allowing the network to explore a wider range of update directions as it encounters new tasks.
\end{remark}

\subsection{Efficient Approximations for Orthogonal Updates}\label{sec:efficient-approx}

In Section~\ref{sec: update rule}, we introduced three ways to construct the orthogonal transformations in a COET update. Applying Eq.~\eqref{eqn:coet-rms-w.o.} directly at every optimizer step can be computationally expensive, particularly for the Cayley transform and the polar retraction, whose formulas involve a matrix inverse and a matrix inverse square root, respectively.  To reduce this cost, we use a Taylor polynomial for the exponential map, a truncated Neumann series for the Cayley transform, and Newton--Schulz iteration for the polar retraction.

Let $A=-\eta\alpha_t S$, where $S$ denotes either $S_L$ or $S_R$. We describe each approximation for a single orthogonal transformation and apply it to both sides of $W^{(t)}$.

\noindent\textbf{Taylor polynomial for the exponential map.} We approximate $\exp(A)$ by its degree-$p$ Taylor polynomial
\begin{equation}
    T_p(A) = \sum_{j=0}^{p}\frac{A^j}{j!}.
\end{equation}

\noindent\textbf{Cayley--Neumann construction for the Cayley transform.} Following the Cayley--Neumann construction~\cite{liu2021orthogonal,qiu2023controlling,qiu2025reparameterized}, we approximate $(I-A/2)^{-1}$ by truncating its Neumann series. This gives the following degree-$p$ approximation to $\Phi_{\mathrm{cay}}(A)$,
\begin{equation}
    C_p(A)
    := \left(I+\frac{A}{2}\right)\sum_{j=0}^{p-1}\left(\frac{A}{2}\right)^j
    = I+2\sum_{j=1}^{p-1}\left(\frac{A}{2}\right)^j+\left(\frac{A}{2}\right)^p.
\end{equation}

\noindent\textbf{Newton--Schulz iteration for the polar retraction.} To approximate the polar factor of $I+A$, we start directly from $Q_0=I+A$ and apply the Newton--Schulz iteration
\begin{equation}\label{eq:newton-schulz}
    Q_{j+1} = Q_j-\frac{1}{2}Q_j\bigl(Q_j^\top Q_j-I\bigr),
    \qquad j=0,\ldots,k-1.
\end{equation}

The Newton--Schulz iteration~\cite{higham2008functions} has been successfully used in Muon to orthogonalize its momentum update~\cite{jordan2024muon,liu2025muon}. \textit{In COET, however, we omit the Frobenius norm normalization that Muon applies before the iteration.} Instead, we initialize the iteration directly at $Q_0=I+A$. Since $A$ is skew-symmetric, the first-order terms cancel, giving $Q_0^\top Q_0-I=-A^2$. Thus, $Q_0$ is already close to orthogonal for small steps. In Appendix~\ref{app:unscaled-ns}, we explain why normalization can be omitted in COET and derive a more numerically stable form of the Newton--Schulz iteration for FP32 arithmetic.

\begin{figure}[htbp]
    \centering
    \begin{subfloat}
        \centering
        \includegraphics[width=\linewidth]{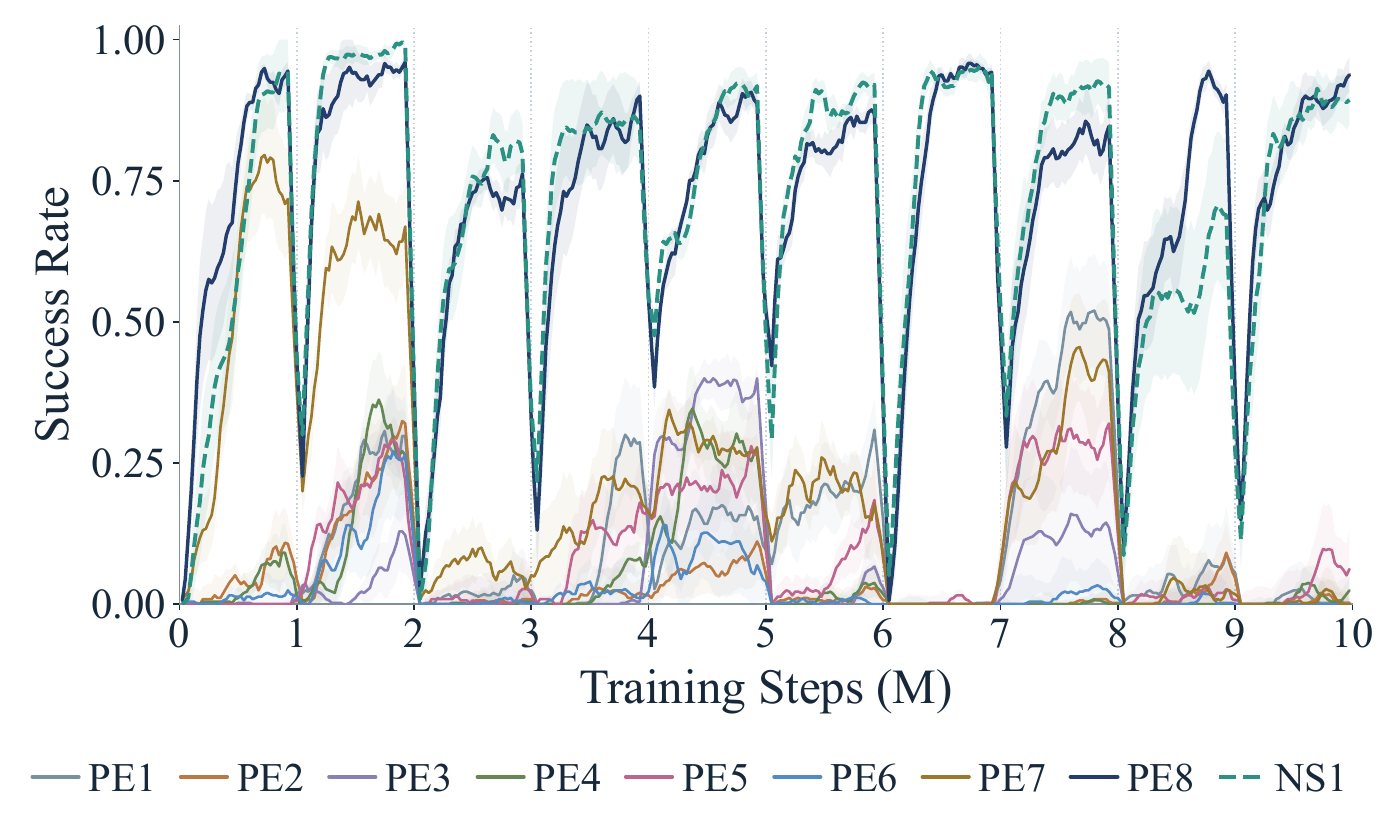}
    \end{subfloat}
    \vspace{-20 pt}
    \caption{Learning curves of COET on MetaWorld with different numbers of Polar Express (PE)  and a single unnormalized Newton--Schulz (NS).}
\label{fig:iter-PE-NS}
\end{figure}

To evaluate this choice, we compare two ways of approximating $\operatorname{polar}(I+A)$ in COET. For the normalized approximation, we use Polar Express~\cite{amsel2026polar}, which normalizes the input and uses iteration-specific polynomials to approximate the polar factor in fewer iterations than the standard Newton--Schulz method. For the unnormalized approximation, we start directly from $Q_0=I+A$ and apply Eq.~\eqref{eq:newton-schulz}. In our experiments, however, Polar Express requires eight iterations to achieve task performance comparable to that of a single unnormalized Newton--Schulz iteration, as shown in Fig.~\ref{fig:iter-PE-NS}.

\begin{table}[htbp]
\centering
\caption{Approximation error in the spectral norm as $\rho=\lVert A\rVert_2\to0$ for a fixed budget of $m$ matrix products per factor.}
\label{tab:approximation-error}
\begingroup
\setlength{\tabcolsep}{3pt}
\renewcommand{\arraystretch}{1.5}
\small
\begin{tabular*}{\columnwidth}{@{\extracolsep{\fill}}lcc@{}}
\toprule
Approximation & Degree or steps & Approximation error \\
\midrule
Taylor & $p=m+1$ & $O(\rho^{m+2})$ \\
Cayley--Neumann & $p=m+1$ & $O(\rho^{m+1})$ \\
Newton--Schulz & $k=\lfloor m/2\rfloor$ & $O(\rho^{2^{k+1}})$ \\
\bottomrule
\end{tabular*}
\endgroup
\end{table}

We next compare the three approximations under a fixed budget of $m$ matrix products per rotation factor. We derive the local error bounds in Appendix~\ref{app:approximation-error} and summarize them in Table~\ref{tab:approximation-error}. As $\rho=\lVert A\rVert_2\to0$, the Taylor and Cayley--Neumann errors scale as $\rho^{m+2}$ and $\rho^{m+1}$, respectively. Both exponents grow linearly with $m$. For the polar retraction, the initial error is of order $\rho^2$, and each Newton--Schulz iteration doubles the exponent at a cost of two matrix products. Our analysis therefore shows that, for any fixed $m\geq4$, the Newton--Schulz error decays the fastest as $\rho\to0$. However, this advantage need not translate into better task performance in COET because the three exact maps generally produce different rotations for the same step size, as discussed in Remark~\ref{rem:comparison-three-maps}.

\section{Experiments}
\subsection{Experimental Setup}
\noindent\textbf{Benchmarks.} We evaluate COET on CRL task sequences from three benchmarks: MetaWorld~\cite{yu2020meta}, the DeepMind Control Suite (DMC)~\cite{tassa2018deepmind}, and Procgen~\cite{cobbe2020leveraging}.

\textbf{MetaWorld} is a suite of robotic manipulation tasks in which the agent controls a Sawyer arm through a four-dimensional continuous action space. We train on five sequences, each consisting of ten tasks, with $10^6$ environment steps per task.

\textbf{DMC} is a suite of continuous control tasks for simulated agents. We use three task sequences, namely Continual Walker (Stand $\rightarrow$ Walk $\rightarrow$ Run), Continual Quadruped (Walk $\rightarrow$ Run $\rightarrow$ Walk), and Continual Dog (Stand $\rightarrow$ Walk $\rightarrow$ Run $\rightarrow$ Trot). We train for $999{,}424$ environment steps per task and retain the policy and optimizer state across task switches.

\textbf{Procgen} is a suite of procedurally generated games with $64 \times 64$ RGB observations and a discrete action space. We train on five fixed levels of CaveFlyer in hard mode, with $2 \times 10^6$ environment steps per level.

\noindent\textbf{Baselines.} We use a standard Proximal Policy Optimization (PPO) agent~\cite{schulman2017proximal} as our vanilla baseline. We also compare COET with five regularization methods and three reset methods for preserving plasticity. The regularization baselines are L2-init~\cite{pmlr-v274-kumar25a}, Parseval regularization~\cite{chung2024parseval}, spectral regularization~\cite{lewandowski2025learning}, isometry regularization~\cite{rosseau2026preserving}, and double soft orthogonality (DSO) regularization~\cite{NEURIPS2018_bf424cb7}. Among the reset methods, Recycling Dormant Neurons (ReDo)~\cite{sokar2023dormant} and Continual Backprop (CBP)~\cite{dohare2024loss} reinitialize selected units, while Shrink and Perturb (S\&P)~\cite{ash2020warm} applies a soft reset to the weights.

More details about the benchmarks and baselines can be found in Appendix~\ref{sec:experiment details}.

\begin{figure*}[t]
    \centering
    \subfloat{\includegraphics[width=\linewidth]{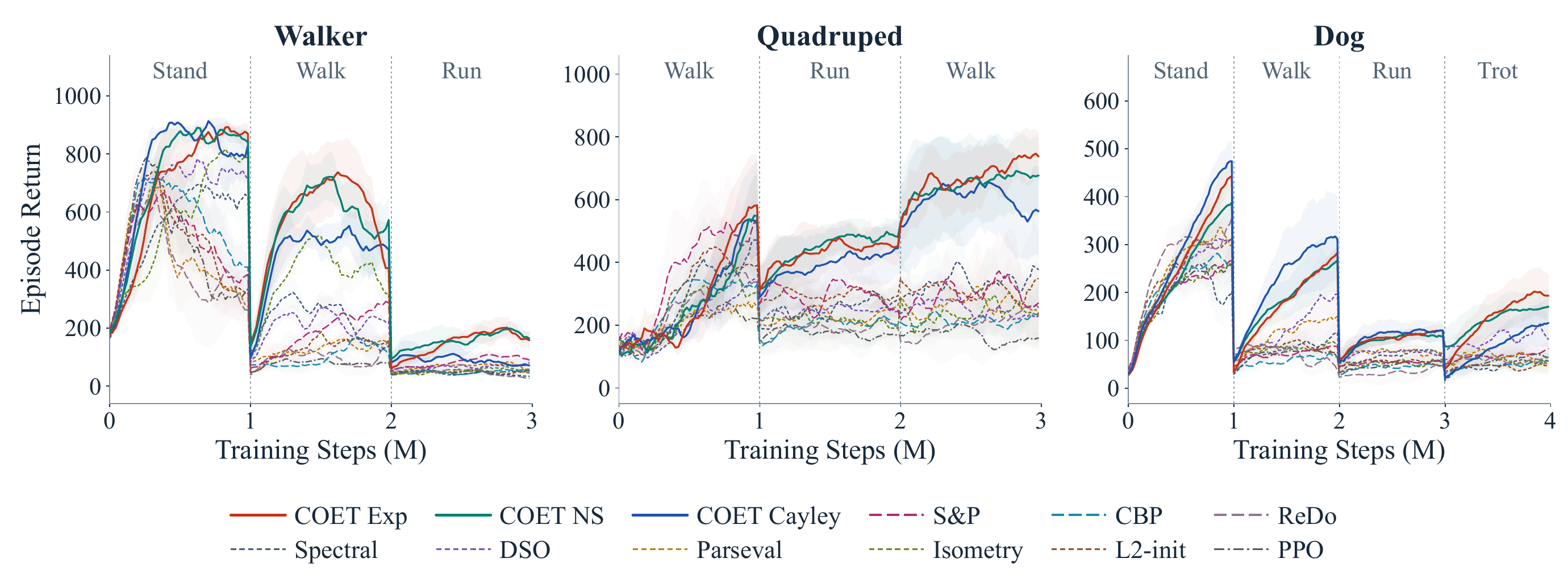}}
    \caption{Learning curves of COET and baseline methods on three DMC task sequences, namely Continual Walker, Continual Quadruped, and Continual Dog.}
\label{fig:DMC}
\end{figure*}

\subsection{Experimental Results}
\begin{figure}[htbp]
    \centering
    \includegraphics[width=\linewidth]{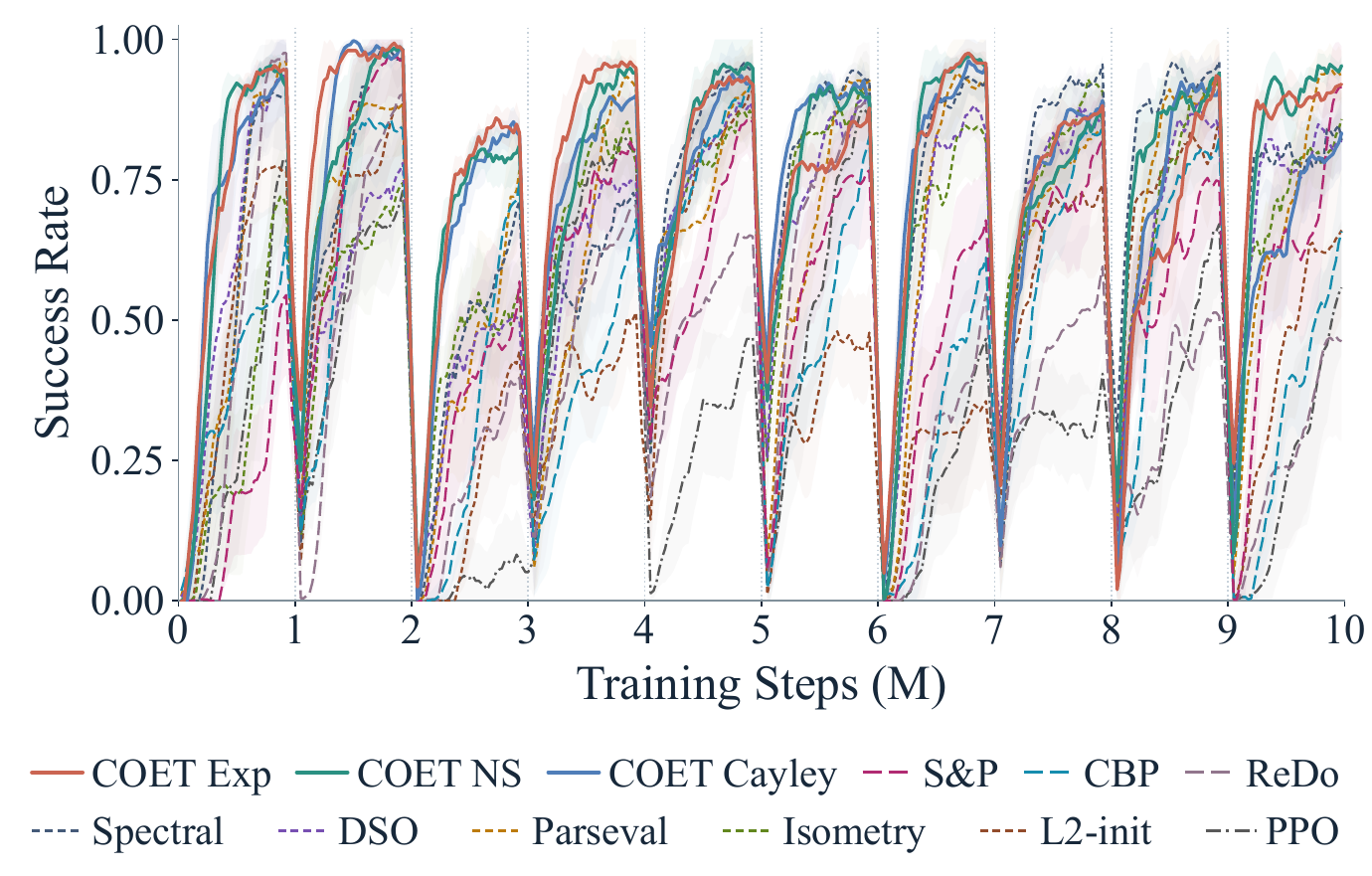}
    \caption{Learning curves of COET and baseline methods on MetaWorld.}
    \label{fig:Metaworld-COET-w.o.}
\end{figure}
\noindent\textbf{MetaWorld.}
As shown in Fig.~\ref{fig:Metaworld-COET-w.o.} and \ref{fig:w_wo_RMS_AUC}, all three COET variants achieve a higher overall AUC than the baseline methods, with COET Exp achieving the highest AUC. The advantage of COET is particularly evident on the third and fourth tasks, where the agent learns faster and attains higher success rates than most baselines. Among the baselines, spectral regularization remains competitive throughout the task sequence, particularly on the eighth and ninth tasks. On the final task, COET Exp and COET NS quickly recover from the initial drop in success rate and maintain high success rates throughout the remainder of training. These results suggest that COET helps preserve the agent's ability to adapt to new tasks over prolonged training.

\noindent\textbf{DMC.} As shown in Fig.~\ref{fig:DMC}, several baselines perform competitively with COET on the first task of each sequence, but substantial differences emerge as training progresses. On Continual Walker and Continual Dog, all three COET variants learn the second task faster and achieve higher episode returns than most baselines. On the final task of both sequences, COET Exp and COET NS continue to show substantial improvements in episode returns, whereas most baselines make little progress. On Continual Quadruped, the performance gap is most pronounced on the final task, where the agent revisits the first task. All three COET variants quickly surpass their previous peak returns on this task, while most baselines struggle to recover their earlier performance.

\begin{figure}[htbp]
    \centering
    \includegraphics[width=\linewidth]{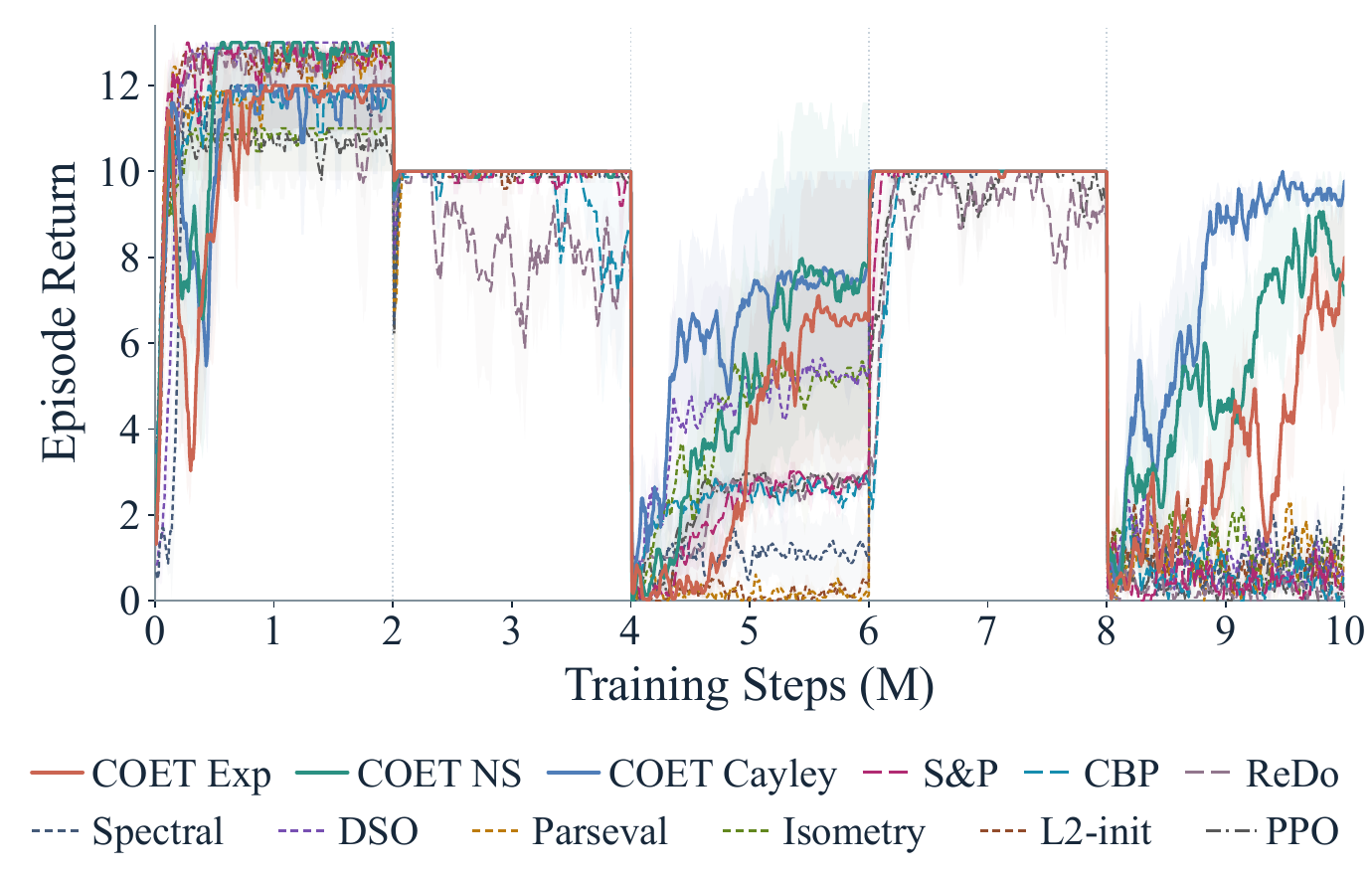}
    \caption{Learning curves of COET and baseline methods on Procgen.}
    \label{fig:CaveFlyer-COET-w.o.}
\end{figure}

\noindent\textbf{Procgen.} As shown in Fig.~\ref{fig:CaveFlyer-COET-w.o.}, most methods achieve comparable episode returns on the second and fourth levels of CaveFlyer, but substantial differences emerge on the third and final levels. On the third level, COET Cayley learns the fastest, followed by COET NS, which eventually achieves comparable returns. The performance gap between COET and the baselines is most pronounced on the final level, where episode returns initially drop to nearly zero for all methods. All three COET variants subsequently recover, whereas the baselines show little improvement throughout training on this level. In particular, COET Cayley achieves the highest episode returns among the three variants and maintains its lead until the end of training.

\subsection{Ablation Study}

\begin{figure*}[t]
    \centering
    \subfloat[Initialization strategy.\label{fig:initialization_COET}]{%
        \includegraphics[height=0.193\textwidth]{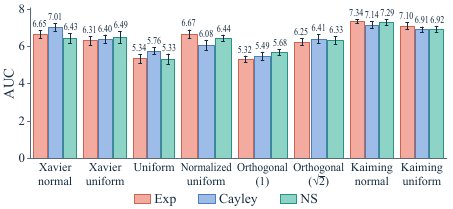}}%
    \hfill
    \subfloat[Consistent update.\label{fig:w_wo_RMS_AUC}]{%
        \includegraphics[height=0.193\textwidth]{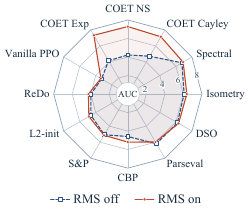}}%
    \hfill
    \subfloat[Approximation error.\label{fig:approx_error}]{%
        \includegraphics[height=0.193\textwidth]{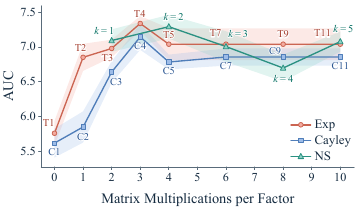}}
    \caption{Ablation studies of COET on MetaWorld. (a) AUC under eight initialization strategies. (b) AUC of COET and the baselines with and without consistent updates. (c) AUC under different matrix multiplication budgets for the three approximation methods.}
    \label{fig:metaworld-ablations}
\end{figure*}

\noindent\textbf{Initialization strategy.} We evaluate COET on MetaWorld using the eight initialization strategies described in Section~\ref{sec: initialization strategy}. As shown in Fig.~\ref{fig:initialization_COET}, all three COET variants achieve their highest AUC with Kaiming normal initialization. Increasing the gain of orthogonal initialization from $1$ to $\sqrt{2}$ narrows the performance gap, but the AUC remains lower than with either Kaiming initialization. This rescales the singular values while preserving the flat spectrum, leaving the dimension of the update space unchanged. Both Kaiming initializations produce nonflat spectra with distinct singular values almost surely. As discussed in Remark~\ref{rem:update-dimension}, this allows COET to explore a wider range of update directions when adapting to new tasks. However, whether these additional directions improve plasticity depends on how useful they are for learning new tasks.

\noindent\textbf{Consistent update.} We evaluate the effect of consistent updates on plasticity in CRL. As shown in Fig.~\ref{fig:w_wo_RMS_AUC}, consistent updates improve AUC on MetaWorld for all baselines except Parseval regularization with learnable diagonal layers~\cite{chung2024parseval}. When these layers are removed, consistent updates improve AUC at every regularization strength tested, as shown in Fig.~\ref{fig:consistent_update}. COET benefits the most from consistent updates. Even without consistent updates, all three COET variants outperform vanilla PPO. Applying consistent updates further widens this gap, yielding substantial gains for COET but only a marginal improvement for vanilla PPO. To understand why COET benefits so much, we examine $\operatorname{RMS}(\Delta W/\eta)$ in each hidden layer of the actor and critic. As shown in Fig.~\ref{fig:consistent_update_COET_woRMS}, update magnitudes vary considerably across layers without RMS scaling, particularly in the actor network. Consistent updates keep $\operatorname{RMS}(\Delta W/\eta)$ close to the target $c$ across all hidden layers throughout training. We further examine the sensitivity of COET to the target RMS $c$. Fig.~\ref{fig:ablation-c} shows that COET achieves its highest AUC at $c=0.2$, consistent with the value used in~\cite{liu2025muon,shi2026pion}. Finally, we compare our layerwise consistent update rule with global RMS scaling, which applies a shared scaling factor to all hidden layers. As shown in Fig.~\ref{fig:ablation-global-layerwise-rms}, layerwise scaling achieves a higher AUC than global scaling for all three COET variants. Further discussion of consistent updates is provided in Appendices~\ref{sec:further-analysis-consistent-update} and~\ref{sec:comparison-global-layer-RMS}.

\noindent\textbf{Approximation error.} We investigate how approximation accuracy affects plasticity in CRL. As shown in Fig.~\ref{fig:approx_error}, COET achieves its highest AUC with fourth-order Taylor and Cayley--Neumann approximations and two Newton--Schulz iterations. Further reducing the approximation error does not consistently improve AUC. To understand how these approximations affect spectral preservation during training, we measure the relative deviation of the singular values of each hidden weight matrix from their initial values. As shown in Fig.~\ref{fig:spectral_drift}, T1, C1, and C2 exhibit substantial spectral drift across all four hidden layers and yield the lowest AUCs. Increasing the approximation order to T2 and C3 reduces spectral drift by several orders of magnitude, accompanied by a substantial improvement in AUC. For NS, even a single iteration keeps the mean spectral drift below $0.04\%$ in every hidden layer throughout training and achieves a higher AUC than T3 and C3 under the same computational budget. Further discussion is provided in Appendix~\ref{sec:spectral-drift}.

\subsection{Comparison with L2-init Regularization}
For a hidden weight matrix $W=U\Sigma V^\top$ with initial value $W_0=U_0\Sigma_0 V_0^\top$, the L2-init penalty~\cite{pmlr-v274-kumar25a} is given by
\begin{equation}
    \label{eq:l2-init}
    \mathcal{R}_{\mathrm{init}}(W)
    = \lVert W-W_0\rVert_F^2
    = \lVert U\Sigma V^\top-U_0\Sigma_0 V_0^\top\rVert_F^2.
\end{equation}
This penalty vanishes if and only if $W=W_0$. Thus, even when $\Sigma=\Sigma_0$, L2-init penalizes changes in $U$ and $V$ that cause $W$ to deviate from $W_0$.

As shown in Eq.~\eqref{eqn:oet-from-initialization}, COET expresses the current weight matrix as
\begin{equation*}
    W_t^{(s+1)} = \bar{R}_t^{(s)} W_{\mathrm{init}} \bar{P}_t^{(s)},
\end{equation*}
where $W_{\mathrm{init}}=W_0$ remains fixed and $\bar{R}_t^{(s)}$ and $\bar{P}_t^{(s)}$ are the accumulated left and right orthogonal transformations, respectively. By Theorem~\ref{thm:oet-spectrum}, exact COET updates keep $\Sigma$ fixed at $\Sigma_0$ while allowing $U$ and $V$ to adapt to the current task. Therefore, COET differs from L2-init in that it allows singular directions to adapt without penalty.

\begin{figure}[htbp]
    \centering
    \includegraphics[width=\linewidth]{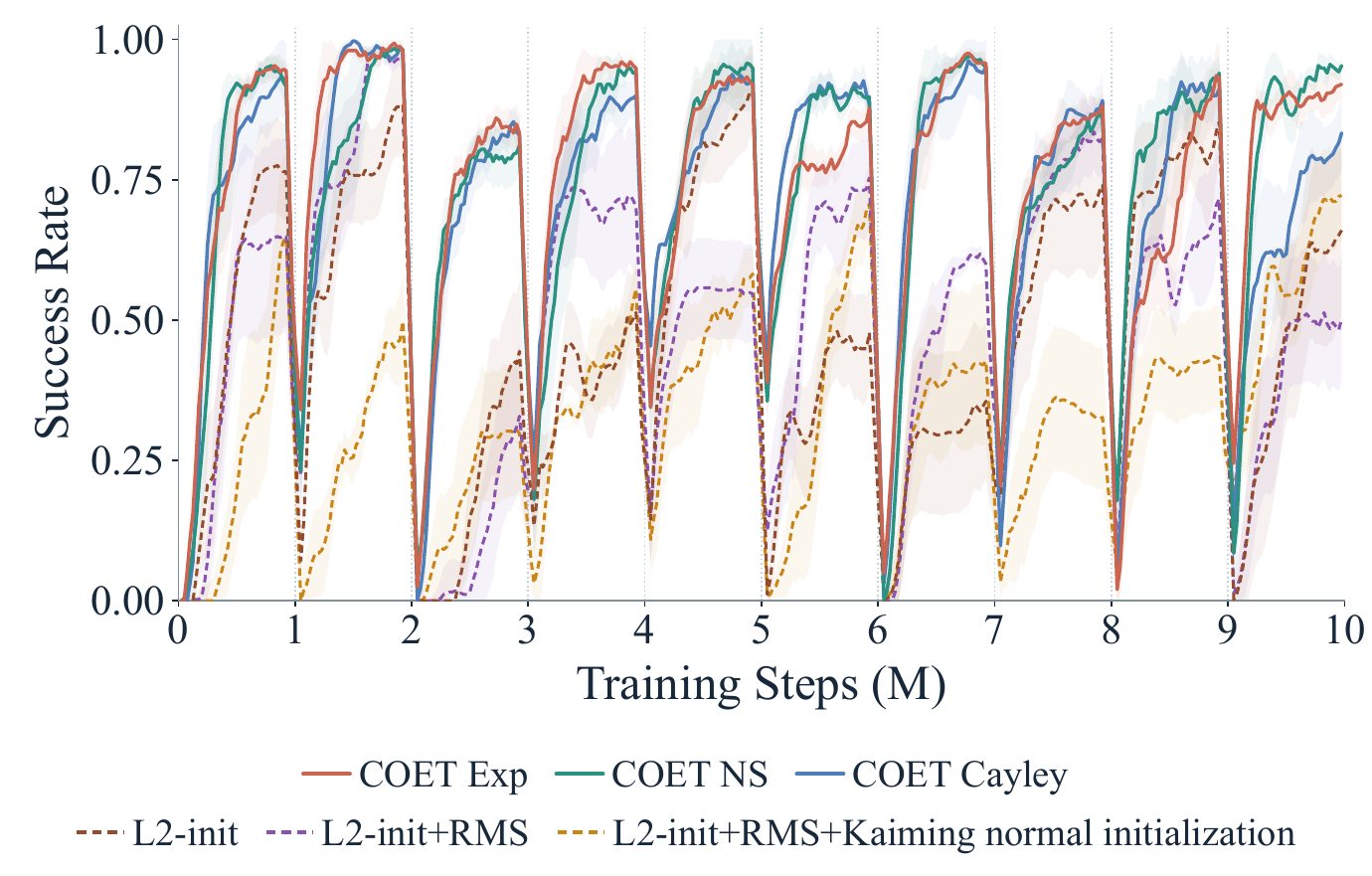}
    \caption{Learning curves of COET and L2-init on MetaWorld.}
    \label{fig:coet_vs_l2init}
\end{figure}

We next examine how consistent updates and Kaiming normal initialization affect L2-init on MetaWorld. With orthogonal initialization, L2-init achieves a slightly higher AUC with consistent updates than with standard Adam (Fig.~\ref{fig:coet_vs_l2init}). When we retain consistent updates and switch to Kaiming normal initialization, the AUC of L2-init drops substantially. The same change in initialization improves AUC for all three COET variants (Fig.~\ref{fig:initialization_COET}).
L2-init encourages each hidden weight matrix to remain close to its initial value, whereas COET aims to preserve only its initial singular values. These results suggest that \textit{leaving the singular directions free to adapt to each task may help COET maintain plasticity on MetaWorld.}
\section{Conclusion and Future Work}
In this paper, we identify a trade-off between enforcing weight orthogonality and adapting to new tasks in CRL.  To address this trade-off, we propose COET, which combines orthogonal equivalence transformations with consistent updates across hidden layers. COET preserves the initial singular values of each hidden weight matrix without adding a spectral penalty to the task loss. Experiments on MetaWorld, DMC, and Procgen show that COET helps agents retain their ability to learn new tasks after multiple task switches.

\textbf{Future work.} Theorem~\ref{thm:update-dimension} shows that a nonflat spectrum allows more independent update directions than a flat one, which may help preserve plasticity. However, our experiments consider only eight commonly used initialization strategies. An interesting direction for future work is to theoretically determine the optimal spectrum to preserve throughout training to maximize plasticity in CRL.

\bibliographystyle{IEEEtran}
\bibliography{references}

\vspace{-10mm}

\begin{IEEEbiography}[{\includegraphics[width=1in,height=1.25in,clip,keepaspectratio]{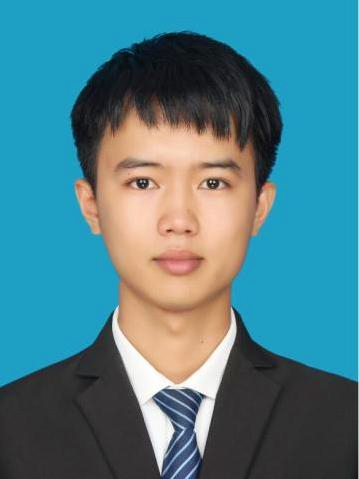}}]{Guodong Zheng} is currently a postdoctoral researcher with Sun Yat-sen University, China. He  received his Ph.D. degree from Huazhong University of Science and Technology, China.  His work appeared in several top-tier ML conferences/journals, including ICML, ICLR, and Neural Networks. His current research interests include optimization, continual learning. 
\end{IEEEbiography}

\vspace{-10mm}

\begin{IEEEbiography}[{\includegraphics[width=1in,height=1.25in,clip,keepaspectratio]{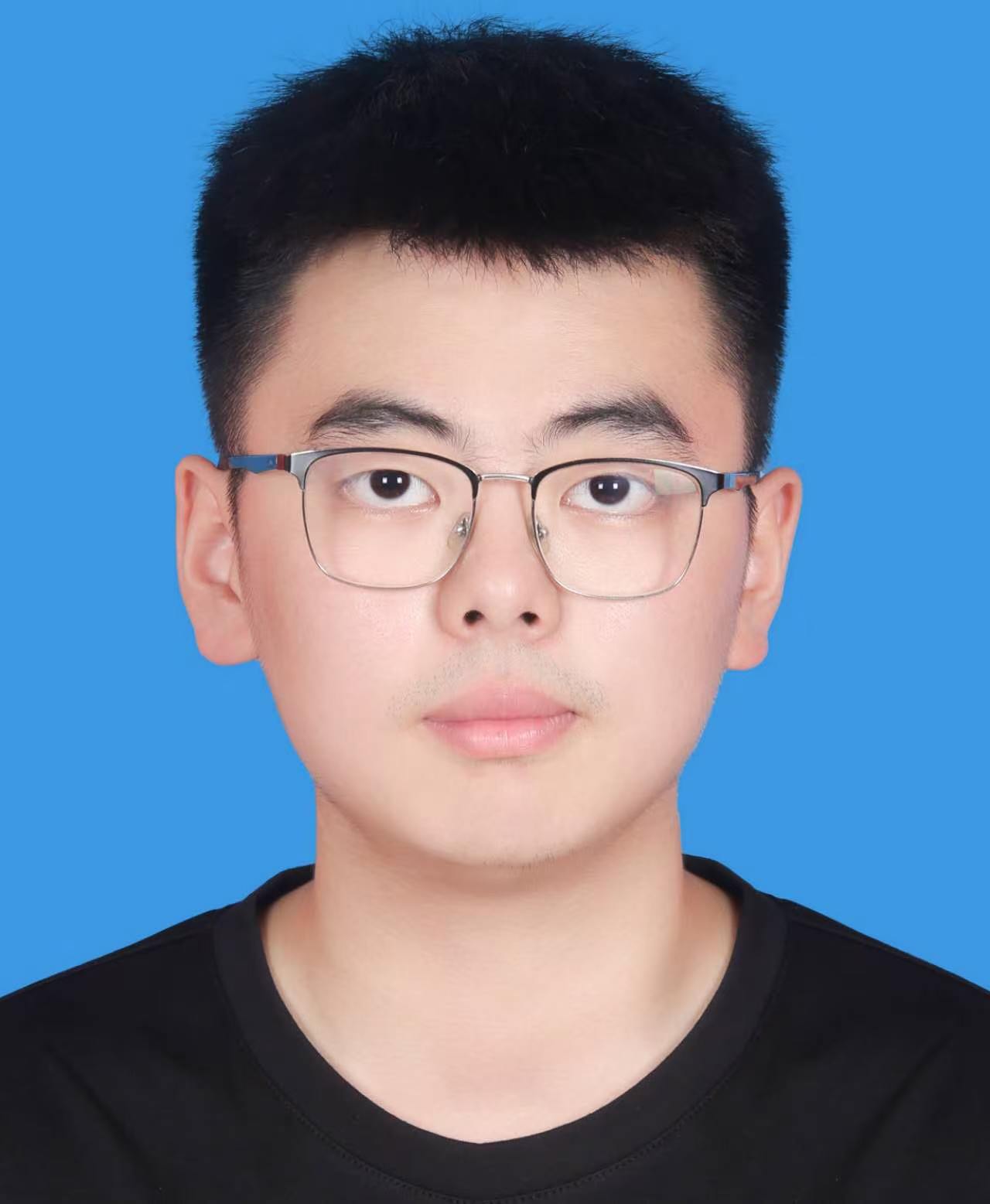}}]{Qiyang Zhou} is currently a Ph.D. student in a joint doctoral training program between Sun Yat-sen University and the Shenzhen Loop Area Institute (SLAI), China. His work appeared in several top-tier ML conferences, including ICML and NeurIPS. He is a recipient of the First-Class Doctoral Fellowship at Sun Yat-sen University. His current research interests include generative reinforcement learning, continual reinforcement learning, and world models.
\end{IEEEbiography}

\vspace{-10mm}

\begin{IEEEbiography}
[{\includegraphics[width=1in,height=1.25in,clip,keepaspectratio]{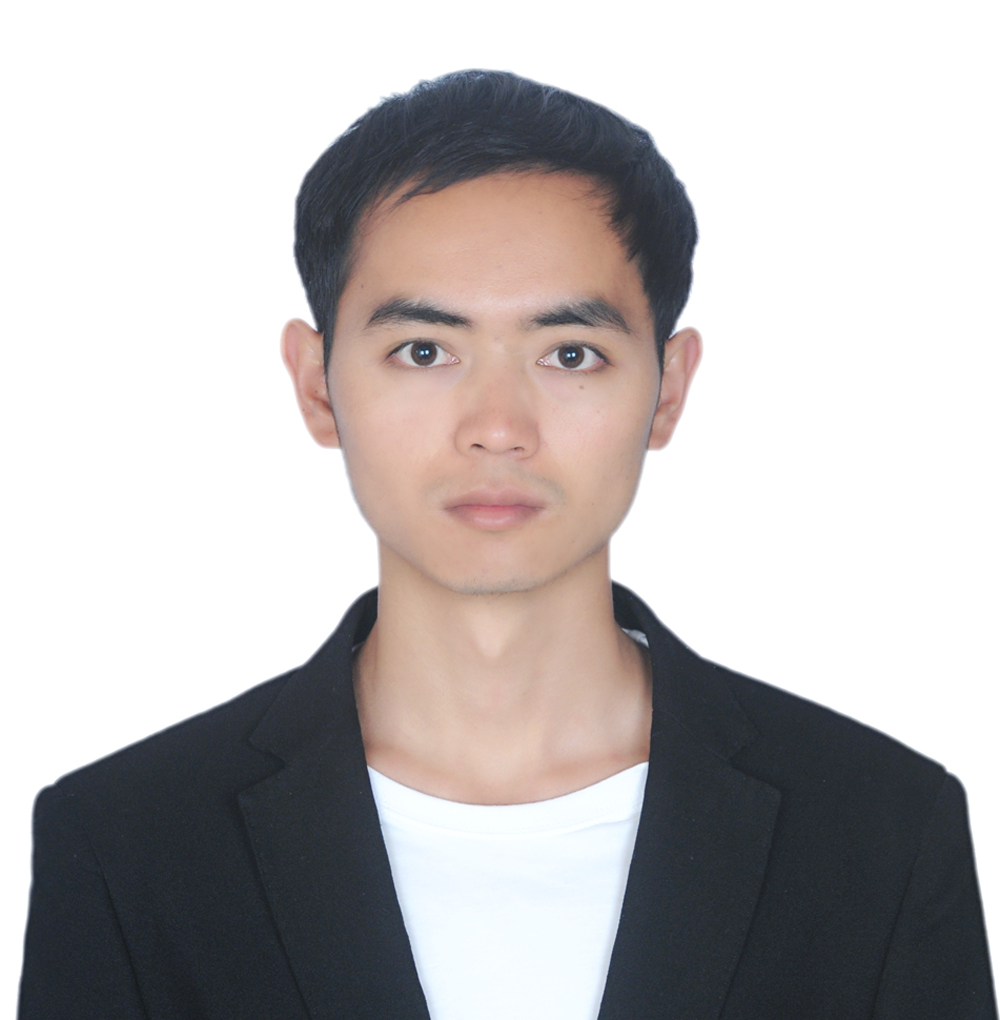}}]{Enneng~Yang} is currently a postdoctoral researcher at Sun Yat-sen University, China. He received his Ph.D. degree from the Software College, Northeastern University, China.
His work appeared in several top-tier ML \& IR conferences/journals, including IEEE TPAMI, IEEE TKDE, JMLR, ICML, NeurIPS, ICLR, ICCV, ACL, WWW, SIGIR, and AAAI. 
His research interests include machine learning and recommendation systems.
\end{IEEEbiography}

\vspace{-10mm}

\begin{IEEEbiography}[{\includegraphics[width=1in,height=1.25in,clip,keepaspectratio]{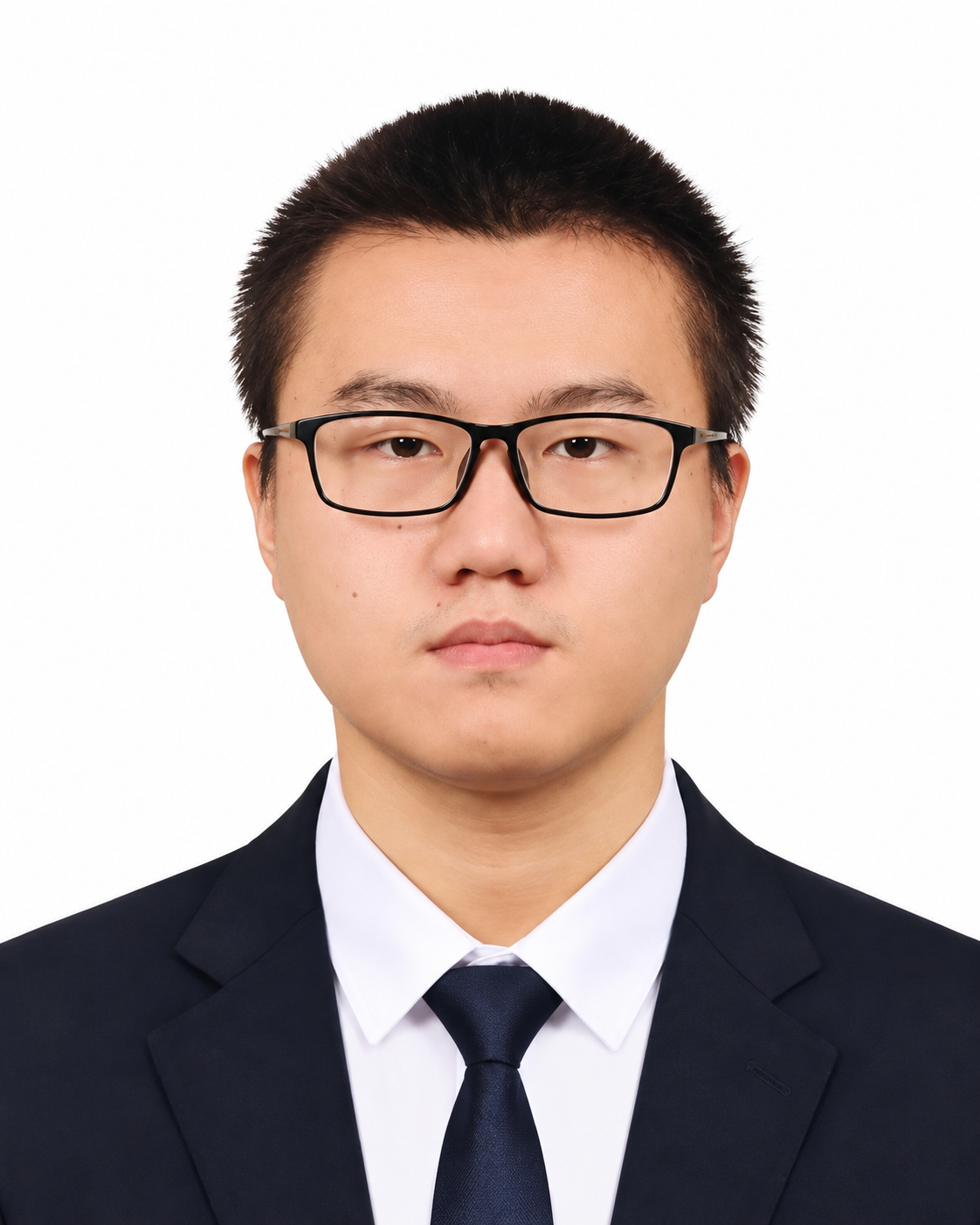}}]{Sijie Yang}
is currently pursuing his bachelor's degree with the School of Cyber Science and Technology, Sun Yat-sen University, China. His current research interests include optimization algorithms, continual learning, and reinforcement learning.
\end{IEEEbiography}

\vspace{-10mm}

\begin{IEEEbiography}[{\includegraphics[width=1in,height=1.25in,clip,keepaspectratio]{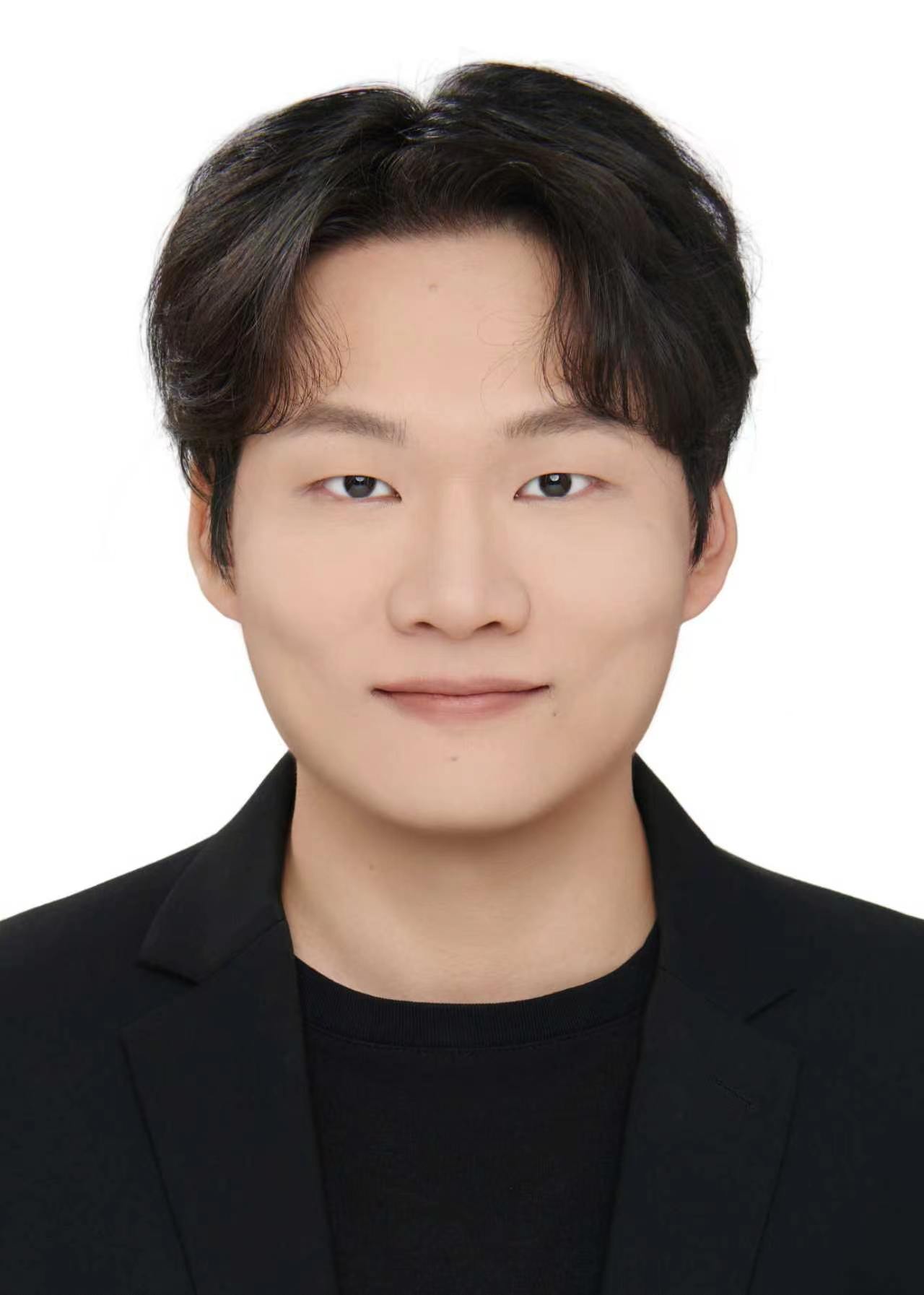}}]{Yihan Chen} is currently a Ph.D. student in applied mathematics at the University of Science and Technology of China. His work has been published or accepted for publication in top-tier conferences/journals, including ICML, the Journal of Graph Theory, and Discrete Mathematics. His current research interests include optimization and continual learning, following earlier work in extremal graph theory and computational complexity.
\end{IEEEbiography}

\vspace{-10mm}

\begin{IEEEbiography}[{\includegraphics[width=1in,height=1.25in,clip,keepaspectratio]{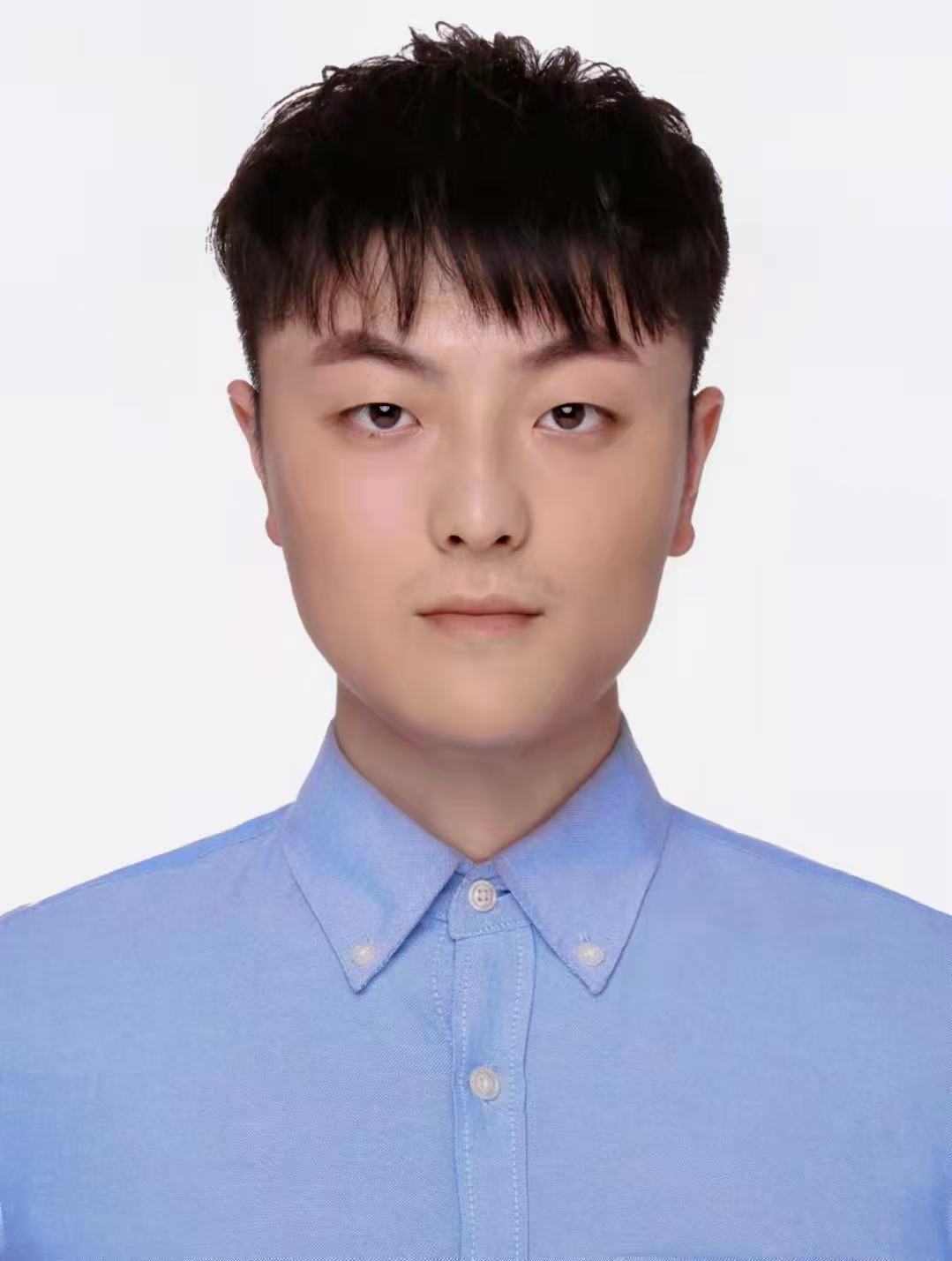}}]{Yan~Sun} is currently a Postdoctoral Researcher with Nanyang Technological University (NTU). He 
received the B.E. degree from the University of Science and Technology of China (USTC) and the Ph.D. degree from the University of Sydney. He has published 10+ first-author papers in leading machine learning venues, including NeurIPS, ICML, ICLR, and IEEE TPAMI. His research interests include machine learning, federated and distributed learning, optimization and generalization, and efficient training and adaptation of large-scale foundation models.
\end{IEEEbiography}

\vspace{-10mm}

\begin{IEEEbiography}[{\includegraphics[width=1in,height=1.25in,clip,keepaspectratio]{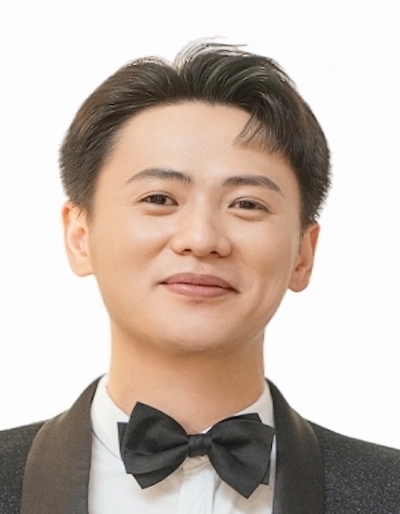}}]{Peng Wang} is currently a postdoctoral researcher with Sun Yat-sen University, China. He  received his Ph.D. degree from Huazhong University of Science and Technology, China. His work appeared in several top-tier ML conferences/journals, including ICML, ICLR, Neural Networks, and Pattern Recognition. His current research interests include the generalization and optimization theories of deep learning. 
\end{IEEEbiography}

\vspace{-10mm}

\begin{IEEEbiography}[{\includegraphics[width=1in,height=1.25in,clip,keepaspectratio]{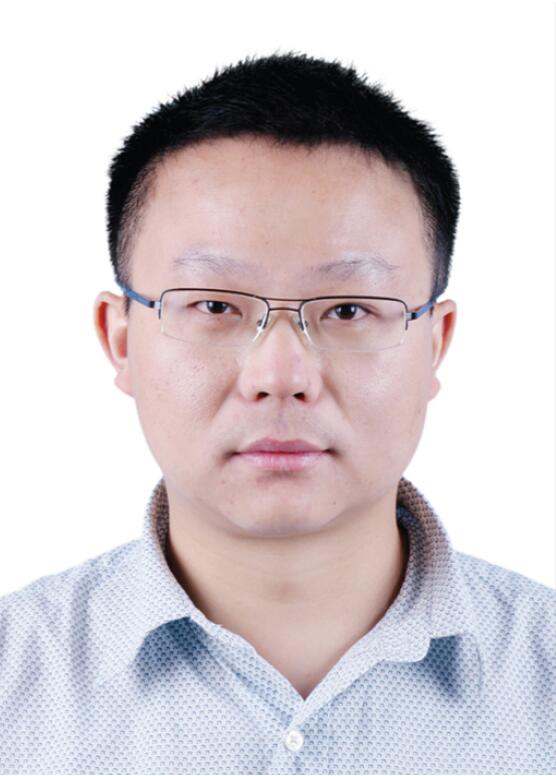}}]{Xiaochun Cao} (Senior Member, IEEE)  received the B.E. and M.E. degrees in Computer Science from Beihang University, Beijing, China, in 1999 and 2002, and the Ph.D. degree from the University of Central Florida, USA, in 2006. He worked as a Research Scientist at ObjectVideo Inc. for three years. From 2008 to 2012, he was a Professor at Tianjin University, China. Before joining Sun Yat-sen University, Shenzhen, he was a Professor at the Institute of Information Engineering, Chinese Academy of Sciences. He is currently the Dean and Professor with the School of Cyber Science and Technology at Sun Yat-sen University, Shenzhen. He has published over 200 papers and received the Piero Zamperoni Best Student Paper Award at \emph{ICPR} in 2004 and 2010. He serves on the Editorial Boards of \emph{IEEE TPAMI} and \emph{IEEE TIP}.
\end{IEEEbiography}

\vspace{-10mm}

\begin{IEEEbiography}[{\includegraphics[width=1in,height=1.25in,clip,keepaspectratio]{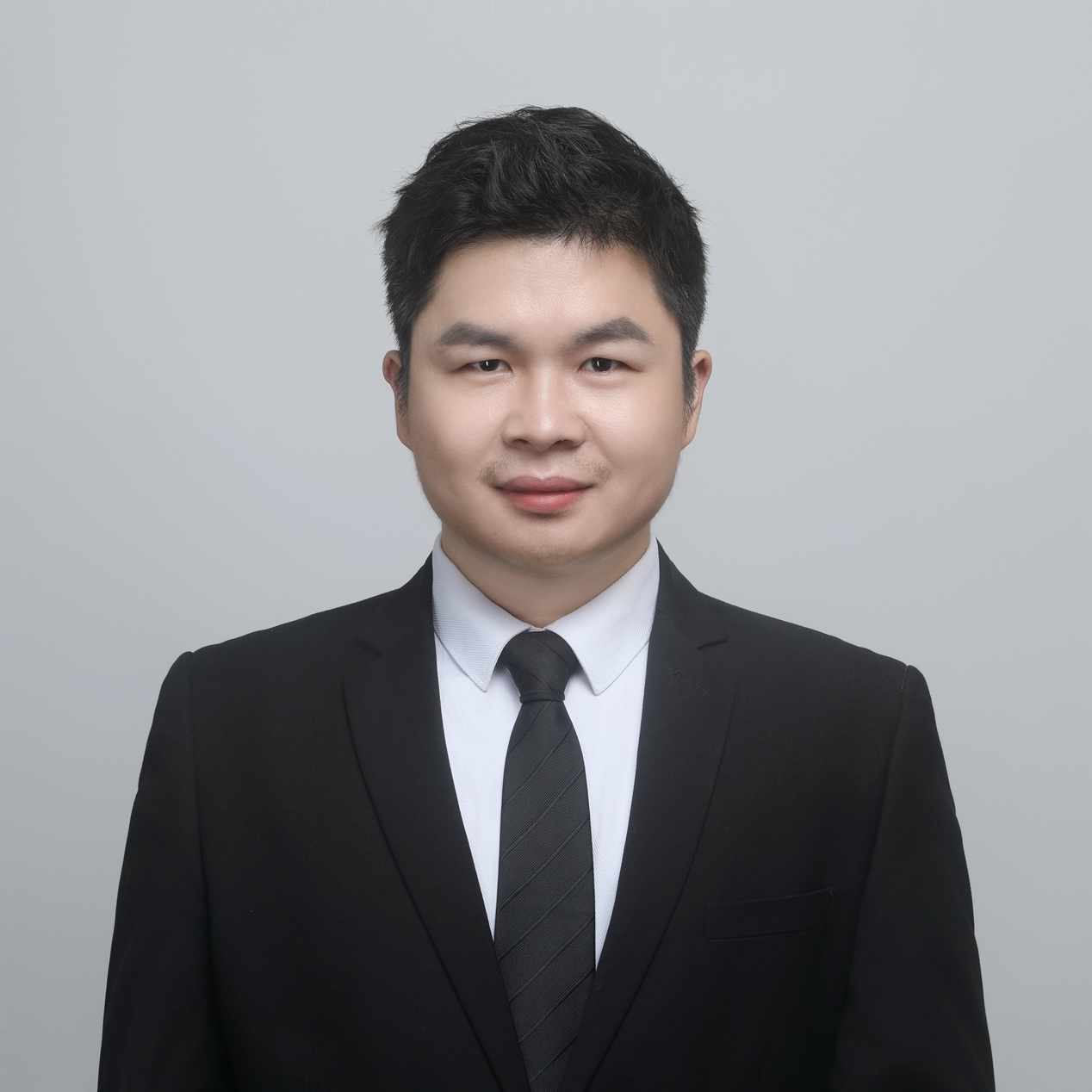}}]{Li~Shen} is currently an associate professor at Sun Yat-sen University. Previously, he was a research scientist at JD Explore Academy, Beijing, and a senior researcher at Tencent AI Lab, Shenzhen. He received his bachelor's degree and Ph.D. from the School of Mathematics, South China University of Technology. His research interests include efficient deep learning, efficient reinforcement learning, optimization and deep learning theory. He has served as the senior program committee for AAAI and IJCAI, area chairs for ICML, NeurIPS, ICLR, CVPR, and ACMMM. He is also the associate editor for IEEE Transactions on Pattern Analysis and Machine Intelligence, IEEE Transactions on Knowledge and Data Engineering, and IEEE Transactions on Multimedia. \end{IEEEbiography}

\newpage
\appendices

\onecolumn
\startcontents[appendix]
\section*{Appendix Contents}
\printcontents[appendix]{}{1}[2]{}
\twocolumn
\section{Experimental Details}\label{sec:experiment details}

We conduct all experiments with three random seeds ($1$, $2$, and $3$). We compute AUC from the original learning curves before smoothing. For DMC and Procgen, we compute the AUC of each run separately and report the mean across the three seeds. For visualization, we smooth each run within individual tasks using a centered five-point moving average, shortening the window at task boundaries. The solid lines and shaded regions represent the mean and one standard error of the mean (SEM) across seeds, respectively.

\subsection{MetaWorld}
\label{sec:metaworld_setup}

\noindent\textbf{Implementation details} We adopt the first five task sequences from the Parseval benchmark~\cite{chung2024parseval}, as listed in Table~\ref{tab:metaworld_sequences}. We use the v3 environments with hidden goal locations and limit each episode to 200 steps. We normalize observations using running means and variances and clip the normalized observations to $[-10,10]$. We divide training rewards by 500 and retain the observation statistics across task switches.

\begin{table*}[htbp]
\centering
\caption{The five MetaWorld task sequences. Arrows indicate the order of training. We omit the v3 suffix from each task name.}
\label{tab:metaworld_sequences}
\small
\renewcommand{\arraystretch}{1.2}
\renewcommand{\tabularxcolumn}[1]{m{#1}}
\setlength{\tabcolsep}{8pt}
\begin{tabularx}{\textwidth}{@{}>{\centering\arraybackslash}m{0.10\textwidth}|>{\raggedright\arraybackslash}X@{}}
\hline
Sequence & \multicolumn{1}{c}{Task order} \\
\hline
1 & \mbox{handle-pull-side}~$\rightarrow$ \mbox{peg-unplug-side}~$\rightarrow$ \mbox{coffee-push}~$\rightarrow$ \mbox{soccer}~$\rightarrow$ \mbox{drawer-close}~$\rightarrow$ \mbox{reach-wall}~$\rightarrow$ \mbox{plate-slide-back}~$\rightarrow$ \mbox{window-open}~$\rightarrow$ \mbox{plate-slide-side}~$\rightarrow$ \mbox{plate-slide-back-side} \\
\hline
2 & \mbox{window-close}~$\rightarrow$ \mbox{window-open}~$\rightarrow$ \mbox{hand-insert}~$\rightarrow$ \mbox{door-lock}~$\rightarrow$ \mbox{reach}~$\rightarrow$ \mbox{button-press}~$\rightarrow$ \mbox{sweep-into}~$\rightarrow$ \mbox{coffee-button}~$\rightarrow$ \mbox{door-close}~$\rightarrow$ \mbox{push} \\
\hline
3 & \mbox{window-close}~$\rightarrow$ \mbox{reach-wall}~$\rightarrow$ \mbox{sweep-into}~$\rightarrow$ \mbox{reach}~$\rightarrow$ \mbox{soccer}~$\rightarrow$ \mbox{coffee-push}~$\rightarrow$ \mbox{plate-slide-side}~$\rightarrow$ \mbox{drawer-close}~$\rightarrow$ \mbox{hand-insert}~$\rightarrow$ \mbox{door-close} \\
\hline
4 & \mbox{plate-slide-back}~$\rightarrow$ \mbox{reach-wall}~$\rightarrow$ \mbox{door-lock}~$\rightarrow$ \mbox{peg-unplug-side}~$\rightarrow$ \mbox{push}~$\rightarrow$ \mbox{button-press}~$\rightarrow$ \mbox{plate-slide-back-side}~$\rightarrow$ \mbox{coffee-push}~$\rightarrow$ \mbox{coffee-button}~$\rightarrow$ \mbox{handle-pull-side} \\
\hline
5 & \mbox{push}~$\rightarrow$ \mbox{coffee-button}~$\rightarrow$ \mbox{sweep-into}~$\rightarrow$ \mbox{door-close}~$\rightarrow$ \mbox{drawer-close}~$\rightarrow$ \mbox{soccer}~$\rightarrow$ \mbox{peg-unplug-side}~$\rightarrow$ \mbox{hand-insert}~$\rightarrow$ \mbox{door-lock}~$\rightarrow$ \mbox{reach} \\
\hline
\end{tabularx}
\end{table*}

\noindent\textbf{Evaluation protocol} We evaluate the policy every $25{,}000$ environment steps over ten episodes in a separate environment. An episode is considered successful if the agent satisfies the task's success criterion at least once. During evaluation, we sample actions from the policy and keep the observation statistics fixed. At each task switch, we evaluate the policy on the new task before training begins. We exclude the evaluation at step 1 and the final evaluation at step $10^7$, when the environment has already returned to the first task.

\noindent\textbf{Performance aggregation} Following~\cite{NEURIPS2021_f514cec8}, we use the interquartile mean (IQM) to aggregate success rates across the five task sequences and three random seeds. Specifically, at each evaluation step, we sort the 15 success rates, discard the three highest and three lowest values, and average the remaining nine. We then compute the AUC of the resulting IQM curve over the 399 evaluation points from step $25{,}000$ to step $9{,}975{,}000$.

For visualization, we smooth the IQM curve using a centered five-point moving average across the entire task sequence. We estimate uncertainty using stratified bootstrap resampling with $5{,}000$ replicates. For each replicate, we sample three complete runs with replacement within each task sequence and recompute the IQM curve and its AUC. The shaded regions indicate one bootstrap standard error of the smoothed IQM curve. We estimate the standard error of AUC from the standard deviation of the bootstrap AUC estimates.

\subsection{DeepMind Control Suite}
\label{sec:dmc_setup}

\noindent\textbf{Implementation details} Following~\cite{pmlr-v267-tang25g}, we flatten the observations and normalize both observations and training rewards, clipping the normalized values to $[-10,10]$. We reset the normalization statistics at each task switch.

\noindent\textbf{Evaluation protocol} We evaluate the policy before training on each task and at the end of the first rollout that reaches or exceeds each multiple of $20{,}000$ environment steps. Each evaluation precedes the corresponding PPO update. We initialize the evaluation environment with a copy of the training observation statistics and report the mean undiscounted return over ten episodes using the original rewards.

For each run, we compute the AUC separately for each task using the 50 recorded evaluation points from step 0 to step $980{,}992$. The overall AUC is the sum of the individual task AUCs. The lines connecting consecutive tasks in the learning curves do not contribute to the AUC.

\subsection{Procgen}
\label{sec:procgen_setup}

\noindent\textbf{Implementation details} We use the same five CaveFlyer levels generated by level seeds 20 through 24 in ascending order for all three training seeds. The policy and value heads share an IMPALA convolutional encoder. We scale pixel values to $[0,1]$. To apply COET to convolutional layers, we reshape each convolutional kernel of size $d_{\mathrm{out}}\times d_{\mathrm{in}}\times k_h\times k_w$ into a matrix of size $d_{\mathrm{out}}\times(d_{\mathrm{in}}k_hk_w)$, with each row corresponding to an output filter.

We normalize training rewards by the running standard deviation of discounted returns with a discount factor of $0.99$ and clip the normalized rewards to $[-10,10]$. The discounted return accumulator resets at episode boundaries and every $1{,}000$ steps. We reset the running normalization statistics at each level change.

\noindent\textbf{Evaluation protocol} We measure online performance using the mean undiscounted return of the five most recently completed training episodes, recorded every $10{,}000$ environment steps. We compute episode returns using the original rewards. The sliding window carries over across level changes, while episodes interrupted by a level change are excluded. Consequently, the first few measurements on a new level may include returns from the preceding level.

We compute the AUC over all $1{,}000$ recorded measurements from $0.01$ to $10$ million environment steps. The additional ten evaluation episodes conducted at the end of each level are excluded from both the training budget and the AUC.

\subsection{Hyperparameter Settings}

Table~\ref{tab:hyperparameters} lists the hyperparameter search grids and the selected configurations for each COET map. We use $[a,b]$ to denote a logarithmic grid with a factor of ten between consecutive values, including both endpoints, and braces to denote individual candidates. 

\begin{table*}[t]
\centering
\caption{Hyperparameters and search grids for MetaWorld, DMC, and Procgen.
The lower panel gives the selected COET configurations.}
\label{tab:hyperparameters}
\small
\renewcommand{\arraystretch}{1.12}
\setlength{\extrarowheight}{0.6pt}
\renewcommand{\tabularxcolumn}[1]{m{#1}}
\renewcommand{\multirowsetup}{\centering}
\setlength{\tabcolsep}{3pt}
\begin{tabularx}{\textwidth}{
    @{}
    >{\centering\arraybackslash}m{0.137\textwidth}|
    >{\raggedright\arraybackslash}m{0.243\textwidth}|
    *{3}{>{\centering\arraybackslash}X}
    @{}
}
\hline
\textbf{Agent} & \textbf{Hyperparameter} & \textbf{MetaWorld} & \textbf{DMC} & \textbf{Procgen} \\
\hline
\multirow{15}{=}{Vanilla PPO}
& Network & MLP ($64,64$) & MLP ($256,256$) & IMPALA CNN \\
& Activation & $\tanh$ & ReLU & ReLU \\
& Learning rate & $3\times10^{-4}$ & $3\times10^{-4}$ & $10^{-3}$ \\
& Learning rate schedule & Constant & Constant & Constant \\
& Optimizer & Adam & Adam & Adam \\
& Discount factor $\gamma$ & $0.99$ & $0.99$ & $0.999$ \\
& GAE parameter $\lambda$ & $0.95$ & $0.95$ & $0.95$ \\
& Parallel environments & $1$ & $1$ & $1$ \\
& Rollout steps per environment & $2{,}048$ & $2{,}048$ & $1{,}000$ \\
& Minibatch size & $64$ & $64$ & $125$ \\
& Epochs per update & $10$ & $10$ & $3$ \\
& PPO clipping coefficient & $0.2$ & $0.2$ & $0.2$ \\
& Entropy coefficient & $0$ & $0$ & $0.01$ \\
& Value loss coefficient & $0.5$ & $0.5$ & $0.5$ \\
& Maximum gradient norm & $0.5$ & $0.5$ & $0.5$ \\
\hline
\multirow{1}{=}{Parseval}
& Regularization coefficient & $[10^{-5},10^{-1}]$ & $[10^{-4},1]$ & $[0.1,100]$ \\
\hline
Isometry & Regularization coefficient & $[10^{-5},10^{-1}]$ & $[10^{-4},1]$ & $[0.1,100]$ \\
\hline
DSO & Regularization coefficient & $[10^{-5},10^{-1}]$ & $[10^{-4},1]$ & $[0.1,100]$ \\
\hline
\multirow{1}{=}{Spectral}
& Regularization coefficient & $[10^{-5},10^{-1}]$ & $[10^{-4},1]$ & $[0.1,100]$ \\
\hline
L2-init & Regularization coefficient & $[10^{-4},10^{-1}]$ & $[10^{-4},1]$ & $[0.1,100]$ \\
\hline
\multirow{3}{=}{Shrink and Perturb}
& Optimizer & AdamW & AdamW & AdamW \\
& Weight decay & $[10^{-5},10^{-2}]$ & $[10^{-5},10^{-2}]$ & $[10^{-5},10^{-2}]$ \\
& Perturbation scale & $[10^{-5},10^{-2}]$ & $[10^{-5},10^{-2}]$ & $[10^{-5},10^{-2}]$ \\
\hline
\multirow{3}{=}{ReDo}
& Dormancy threshold & $\{0.01,0.025,0.05,0.1\}$ & $\{0.01,0.025,0.05,0.1\}$ & $\{0.01,0.025,0.05,0.1\}$ \\
& Recycling period (PPO epochs) & $10$ & $10$ & $10$ \\
& Activation samples & $512$ & $512$ & $512$ \\
\hline
\multirow{3}{=}{CBP}
& Replacement rate & $[10^{-6},10^{-3}]$ & $\{1,10,50,100\}\times10^{-5}$ & $[10^{-6},10^{-3}]$ \\
& Maturity (optimizer updates) & $1{,}000$ & $1{,}000$ & $1{,}000$ \\
& Utility decay & $0.99$ & $0.99$ & $0.99$ \\
\hline
\multirow{4}{=}{COET}
& RMS scaling constant $c$ & $0.2$ & $0.2$ & $0.2$ \\
& Taylor degree $p$ (Exp) & $4$ & $4$ & $4$ \\
& Polynomial degree $p$ (Cayley) & $4$ & $4$ & $4$ \\
& NS iterations $k$ (Polar) & $2$ & $2$ & $2$ \\
\hline
\end{tabularx}

\medskip
\begin{tabularx}{\textwidth}{
    @{}
    >{\centering\arraybackslash}m{0.137\textwidth}|
    >{\centering\arraybackslash}m{\dimexpr0.123\textwidth-6pt\relax}
    >{\centering\arraybackslash}m{0.12\textwidth}|
    *{3}{>{\centering\arraybackslash}X}
    @{}
}
\hline
\textbf{Benchmark} & \textbf{Sequence} & \textbf{Learning rate} & \textbf{COET-Exp} & \textbf{COET-Cayley} & \textbf{COET-NS} \\
\hline
MetaWorld & Sets 1 to 5 & $3\times10^{-3}$ & Kaiming normal & Kaiming normal & Kaiming normal \\
\hline
\multirow{3}{=}{DMC}
& Walker & $3\times10^{-4}$ & Orthogonal ($1$) & Xavier normal & Xavier uniform \\
& Quadruped & $10^{-4}$ & Xavier normal & Xavier normal & Orthogonal ($1$) \\
& Dog & $10^{-4}$ & Orthogonal ($1$) & Uniform & Normalized uniform \\
\hline
Procgen & CaveFlyer & $3\times10^{-4}$ & Normalized uniform & Xavier uniform & Xavier uniform \\
\hline
\end{tabularx}

\smallskip

\end{table*}

\section{Initialization Strategies}
\label{app:initialization methods}

\noindent\textbf{Xavier Normal/Uniform initialization} \cite{glorot2010understanding} scales the sampling distribution according to both layer dimensions. With unit gain, the normal variant samples weight entries independently from $\mathcal{N}(0,2/(d_{\mathrm{in}}+d_{\mathrm{out}}))$. The uniform variant samples entries independently from $\mathcal{U}(-a,a)$, where $a=\sqrt{6/(d_{\mathrm{in}}+d_{\mathrm{out}})}$. Both variants therefore have zero mean and variance $2/(d_{\mathrm{in}}+d_{\mathrm{out}})$.

\noindent\textbf{Kaiming Normal/Uniform initialization} \cite{he2015delving} scales the sampling distribution according to the input fan and the activation function. Under the standard ReLU convention, the normal variant samples entries independently from $\mathcal{N}(0,2/d_{\mathrm{in}})$, while the uniform variant samples entries independently from $\mathcal{U}(-a,a)$, where $a=\sqrt{6/d_{\mathrm{in}}}$. Both variants have zero mean and variance $2/d_{\mathrm{in}}$, corresponding to an initialization gain of $\sqrt{2}$.

\noindent\textbf{(Normalized) Uniform initialization} samples weight entries independently from $\mathcal{U}(-1/\sqrt{d_{\mathrm{in}}},1/\sqrt{d_{\mathrm{in}}})$, giving zero mean and variance $1/(3d_{\mathrm{in}})$. The unnormalized variant matches the default weight initialization of \texttt{nn.Linear} in PyTorch. The normalized variant rescales each sampled incoming weight vector to unit $\ell_2$ norm. Its directions are not uniformly distributed on the unit sphere when $d_{\mathrm{in}}>1$. For both normalized Gaussian and normalized uniform initialization, unit row norms do not generally determine the singular values of the weight matrix.

\noindent\textbf{Orthogonal initialization} \cite{DBLP:journals/corr/SaxeMG13} constructs a random matrix $Q$ with orthonormal columns when $d_{\mathrm{out}}\geq d_{\mathrm{in}}$ and orthonormal rows otherwise. Such a matrix can be obtained through QR decomposition of a Gaussian matrix, transposing the construction for wide matrices. We then set $W=gQ$, where $g$ is the gain factor. The resulting matrix satisfies $W^\top W=g^2I$ in the first case and $WW^\top=g^2I$ in the second. All $\min\{d_{\mathrm{out}},d_{\mathrm{in}}\}$ singular values equal $|g|$.

\section{Proofs and Derivations}
\label{app:proofs}
\subsection{Proof of Theorem \ref{thm:orthogonal-reg-update}}\label{sec:proof-thm-orth-update}

\begin{proof}
Consider the row Gram penalty 
\[F_a(W)=\|WW^\top-aI_m\|_F^2
\] for a target $a>0$. Taking the differential with respect to $W$ gives
\begin{align}
\mathrm{d}F_a(W)
&=2\left\langle WW^\top-aI_m,\,(\mathrm{d}W)W^\top+W(\mathrm{d}W)^\top\right\rangle_F \notag\\
&=4\left\langle (WW^\top-aI_m)W,\,\mathrm{d}W\right\rangle_F.
\end{align}
Hence $\nabla_W F_a(W)=4(WW^\top-aI_m)W$. The column Gram penalty $H_a(W)=\|W^\top W-aI_n\|_F^2$ has gradient $4W(W^\top W-aI_n)$. The two gradients agree for every matrix shape because
\begin{equation}
(WW^\top-aI_m)W=WW^\top W-aW=W(W^\top W-aI_n).
\end{equation}
Parseval therefore gives the gradient of $F_s$. Both branches of Isometry give the gradient of $F_1$, and DSO gives twice that gradient because it sums the row and column penalties.

To compute the magnitude of this gradient, write the thin singular value decomposition as $W=U\Sigma V^\top$, where $\Sigma=\operatorname{diag}(\sigma_1,\ldots,\sigma_r)$. Substitution yields
\begin{equation}
\begin{aligned}
(WW^\top-aI_m)W
=&U(\Sigma^3-a\Sigma)V^\top\\
=&U\operatorname{diag}\!\left(\sigma_i(\sigma_i^2-a)\right)_{i=1}^{r}V^\top.
\end{aligned}
\end{equation}
Since $U$ and $V$ have orthonormal columns, the squared Frobenius norm is
\begin{equation}
\left\|(WW^\top-aI_m)W\right\|_F^2
=\sum_{i=1}^{r}\sigma_i^2(\sigma_i^2-a)^2.
\end{equation}
Multiplying the gradient norm by $\eta\lambda/\sqrt{mn}$ gives the stated RMS for each penalty.
\end{proof}

\subsection{Proof of Theorem \ref{thm:oet-spectrum}}\label{sec:proof-oet-spec}
\begin{proof}
We first trace $W_t^{(s)}$ back to the beginning of task $t$. Repeatedly substituting Equation~(\ref{eqn:oet-within-task}) gives
\begin{equation}
    \label{eq:oet-within-task-unrolled}
    W_t^{(s)}
    =
    \underbrace{
    R_t^{(s-1)}\cdots R_t^{(1)}R_t^{(0)}
    }_{\widetilde{R}_t^{(s)}}
    W_t^{(0)}
    \underbrace{
    P_t^{(0)}P_t^{(1)}\cdots P_t^{(s-1)}
    }_{\widetilde{P}_t^{(s)}}.
\end{equation}
For $s=0$, we define
$\widetilde{R}_t^{(0)}=I_{d_{\mathrm{out}}}$ and
$\widetilde{P}_t^{(0)}=I_{d_{\mathrm{in}}}$.

For task $0$, Eq.~(\ref{eq:oet-task-transition}) and~(\ref{eq:oet-within-task-unrolled}) directly give
\begin{equation}
    W_0^{(s)}
    =
    \widetilde{R}_0^{(s)}
    W_{\mathrm{init}}
    \widetilde{P}_0^{(s)}.
\end{equation}
For any task $t\geq1$, the initial weight is the final weight of task $t-1$. Applying Eq.~\eqref{eq:oet-task-transition} recursively over all preceding tasks gives
\begin{align}
    W_t^{(s)}
    ={}&
    \widetilde{R}_t^{(s)}
    \widetilde{R}_{t-1}^{(S_{t-1})}
    \cdots
    \widetilde{R}_0^{(S_0)}
    W_{\mathrm{init}}
    \widetilde{P}_0^{(S_0)}
    \cdots
    \widetilde{P}_{t-1}^{(S_{t-1})}
    \widetilde{P}_t^{(s)}
    \notag\\
    ={}&
    \widehat{R}_t^{(s)}
    W_{\mathrm{init}}
    \widehat{P}_t^{(s)}.
    \label{eq:oet-all-tasks-unrolled}
\end{align}
Each accumulated matrix is a product of orthogonal matrices. Therefore,
$\widehat{R}_t^{(s)}$ and $\widehat{P}_t^{(s)}$ are also orthogonal. The same conclusion holds for task $0$ by taking
$\widehat{R}_0^{(s)}=\widetilde{R}_0^{(s)}$ and
$\widehat{P}_0^{(s)}=\widetilde{P}_0^{(s)}$.

Let
\begin{equation}
    W_{\mathrm{init}}
    =
    U\Sigma V^{\top}
\end{equation}
be a full singular value decomposition of the initial weight matrix. Substituting it into the corresponding expression for $W_t^{(s)}$ yields
\begin{equation}
    W_t^{(s)}
    =
    \left(\widehat{R}_t^{(s)}U\right)
    \Sigma
    \left(
    \left(\widehat{P}_t^{(s)}\right)^{\top}V
    \right)^{\top}.
\end{equation}
Because $\widehat{R}_t^{(s)}$, $\widehat{P}_t^{(s)}$, $U$, and $V$ are orthogonal, the two matrices surrounding $\Sigma$ are also orthogonal. The expression above is therefore a singular value decomposition of $W_t^{(s)}$ with the same singular-value matrix $\Sigma$ as $W_{\mathrm{init}}$. Hence, all singular values are preserved  across all tasks.
\end{proof}

\subsection{Proof of Theorem~\ref{thm:update-dimension}}
\label{app:proof-update-dimension}

\begin{proof}
Let $W=U\Sigma V^\top$ be a full singular value decomposition of $W$, where $\sigma_1,\ldots,\sigma_r$ are its positive singular values. Let $H=U^\top GV$ and $D=U^\top(S_LW+WS_R)V$. Since multiplication by orthogonal matrices preserves dimension, it suffices to determine the number of independent directions of $D$ as $H$ varies.

Substituting the generators in Eq.~\eqref{eq:coet-generators} gives
\begin{equation}
\begin{aligned}
    D
    &=U^\top(GW^\top W+WW^\top G-2WG^\top W)V\\
    &=H\Sigma^\top\Sigma+\Sigma\Sigma^\top H
    -2\Sigma H^\top\Sigma.
\end{aligned}
\end{equation}
For $1\leq i,j\leq r$, we have
\begin{equation}
    D_{ij}=(\sigma_i^2+\sigma_j^2)H_{ij}
    -2\sigma_i\sigma_jH_{ji}.
\end{equation}
It follows that $D_{ii}=0$. For each pair $1\leq i<j\leq r$, adding and subtracting $D_{ij}$ and $D_{ji}$ yields
\begin{equation}
\label{eq:symmetric-skew-update}
\begin{aligned}
    D_{ij}+D_{ji}
    &=(\sigma_i-\sigma_j)^2(H_{ij}+H_{ji}),\\
    D_{ij}-D_{ji}
    &=(\sigma_i+\sigma_j)^2(H_{ij}-H_{ji}).
\end{aligned}
\end{equation}
Since $\sigma_i,\sigma_j>0$, the skew-symmetric component can always vary freely. For the symmetric component, $(\sigma_i-\sigma_j)^2$ vanishes if and only if $\sigma_i=\sigma_j$. Thus, when $\sigma_i\neq\sigma_j$, the symmetric and skew-symmetric components can vary independently, contributing two independent directions. When $\sigma_i=\sigma_j$, only the skew-symmetric component remains, contributing one independent direction.

Each pair depends only on the corresponding entries $H_{ij}$ and $H_{ji}$. Hence the contributions from different pairs are independent. Among the $\frac{r(r-1)}{2}$ pairs of positive singular values, the number of pairs with equal singular values is $\sum_{l=1}^{q}\frac{k_l(k_l-1)}{2}$. Therefore, the leading $r\times r$ block of $D$ contributes
\begin{equation}
    r(r-1)-\sum_{l=1}^{q}\frac{k_l(k_l-1)}{2}
\end{equation}
independent directions.

For the remaining entries of $D$, we have
\begin{equation}
    D_{ij}=
    \begin{cases}
        \sigma_i^2H_{ij}, & i\leq r,\ j>r,\\
        \sigma_j^2H_{ij}, & i>r,\ j\leq r,\\
        0, & i>r,\ j>r.
    \end{cases}
\end{equation}
Since all positive singular values are nonzero, the upper-right and lower-left blocks contribute $r(n-r)$ and $(m-r)r$ independent directions, respectively. Combining these contributions, we obtain
\begin{equation}
\begin{aligned}
    \dim\mathcal{D}(W)
    &=r(m+n-2r)+r(r-1)-\sum_{l=1}^{q}\frac{k_l(k_l-1)}{2}\\
    &=r(m+n-r-1)-\sum_{l=1}^{q}\frac{k_l(k_l-1)}{2}.
\end{aligned}
\end{equation}

Since $S_L$ and $S_R$ are skew-symmetric, $\mathcal{D}(W)$ is a subspace of the tangent space at $W$ of the manifold of matrices with the same singular values as $W$. Keller~\cite{keller2008multiple} derived the dimension of this manifold by counting the degrees of freedom in the left and right orthogonal transformations. Applying his dimension formula~\cite[Theorem~9]{keller2008multiple}, we obtain exactly the same dimension as that of $\mathcal{D}(W)$ derived above. Hence, the two spaces coincide.
\end{proof}

\subsection{Newton–Schulz Iteration Without Initial Normalization}
\label{app:unscaled-ns}

\noindent\textbf{Why we omit the initial normalization.} Let $A=-\eta\alpha_t S\in\mathbb{R}^{d\times d}$ be the skew-symmetric increment for either the left or the right rotation. We initialize the Newton--Schulz iteration at $Q_0=I+A$. Since $A^\top=-A$, we have
\begin{equation}
    Q_0^\top Q_0-I=(I-A)(I+A)-I=A^\top A.
\end{equation}
It follows that $\lVert Q_0^\top Q_0-I\rVert_2=\lVert A\rVert_2^2$ and that all singular values of $Q_0$ lie in $[1,\sqrt{1+\lVert A\rVert_2^2}]$. Thus, for small steps, $Q_0$ is already close to orthogonal.

Since $\lVert Q_0\rVert_F^2=d+\lVert A\rVert_F^2$, normalizing $Q_0$ by its Frobenius norm would give
\begin{equation}
    \sigma_i\!\left(\frac{Q_0}{\lVert Q_0\rVert_F}\right)
    =\sqrt{\frac{1+\sigma_i(A)^2}{d+\lVert A\rVert_F^2}}
    \approx \frac{1}{\sqrt{d}}
    \qquad (\lVert A\rVert_2\ll 1).
\end{equation}
For large $d$, this normalization would substantially reduce the singular values of $Q_0$, moving them far away from one. Consequently, several additional Newton--Schulz iterations would be required to bring them back close to one. By omitting the initial normalization, COET retains the near-orthogonality of $Q_0$ and requires only a few iterations to approximate the polar factor.

\noindent\textbf{Numerically stable Newton--Schulz iteration.} FP32 has a fixed number of significant digits, so a small correction can be represented accurately on its own but lost when added to one. For small steps, some diagonal entries of $Q_0^\top Q_0=I+A^\top A$ may therefore round to one. Subtracting $I$ then gives zero in those entries even when the corresponding entries of $A^\top A$ are nonzero. To retain these corrections, we update the increment $B_j=Q_j-I$ directly, starting from $B_0=A$. Substituting $Q_j=I+B_j$ into Eq.~\eqref{eq:newton-schulz} gives
\begin{equation}\label{eq:ns-increment}
\begin{aligned}
    Q_j^\top Q_j-I &= (B_j+B_j^\top)+B_j^\top B_j,\\
    B_{j+1} &= B_j-\tfrac12\bigl[(Q_j^\top Q_j-I)+B_j(Q_j^\top Q_j-I)\bigr].
\end{aligned}
\end{equation}
Since $B_0+B_0^\top=0$, the first line gives $A^\top A$ directly without adding $I$. This formulation is algebraically equivalent to Eq.~\eqref{eq:newton-schulz} and still requires two matrix multiplications per iteration. In all COET-NS experiments reported in this paper, we use the numerically stable Newton--Schulz iteration described in Algorithm~\ref{alg:coet-incremental-ns}.

\begin{algorithm}[H]
\caption{Numerically stable Newton--Schulz iteration}
\label{alg:coet-incremental-ns}
\begin{algorithmic}[1]
\Require Skew-symmetric matrix $A$ and iteration count $k$
\State $B_0\gets A$
\For{$j=0,\ldots,k-1$}
    \State $F\gets (B_j+B_j^\top)+B_j^\top B_j$
    \State $B_{j+1}\gets B_j-\tfrac12(F+B_jF)$
\EndFor
\State \Return $B_k$
\end{algorithmic}
\end{algorithm}

\subsection{Approximation Errors of the Three COET Maps}
\label{app:approximation-error}

We derive the local error bounds in Table~\ref{tab:approximation-error} for a fixed budget of $m$ matrix multiplications per rotation factor. Let $A=-\eta\alpha_t S$, where $S$ denotes either $S_L$ or $S_R$, and let $\rho=\lVert A\rVert_2$. For each map $\Phi$, we measure the error of its approximation $\widehat{\Phi}$ in the spectral norm,
\begin{equation}
    E_\Phi(A)=\lVert\widehat{\Phi}(A)-\Phi(A)\rVert_2.
\end{equation}
We derive the errors as $\rho\to0$ in exact arithmetic, so the bounds exclude rounding errors in FP32. The budget covers only the construction of each factor. Applying the factor to the weight matrix requires one additional multiplication for all three methods.

For the Taylor and Cayley--Neumann approximations, we compute successive powers of $A$ and $A/2$, respectively. In both cases, a polynomial of degree $p$ requires $p-1$ matrix multiplications, so we take $p=m+1$.

\medskip
\noindent\textbf{Taylor approximation to the exponential map.} For $T_p(A)=\sum_{j=0}^p A^j/j!$, we write the remainder as
\begin{equation}
    \exp(A)-T_p(A)
    =\frac{A^{p+1}}{(p+1)!}+\sum_{j=p+2}^{\infty}\frac{A^j}{j!}.
\end{equation}
Since $A$ is skew-symmetric, it is normal and satisfies $\lVert A^j\rVert_2=\rho^j$ for every positive integer $j$. By the reverse triangle inequality,
\begin{equation}
    \left|E_{\exp}(A)-\frac{\rho^{p+1}}{(p+1)!}\right|
    \leq \sum_{j=p+2}^{\infty}\frac{\rho^j}{j!}
    =O(\rho^{p+2}).
\end{equation}
Substituting $p=m+1$ yields
\begin{equation}
    E_{\exp}(A)=\frac{\rho^{m+2}}{(m+2)!}+O(\rho^{m+3}).
\end{equation}

\begin{figure*}
    \centering
    \subfloat{\includegraphics[width=\linewidth]{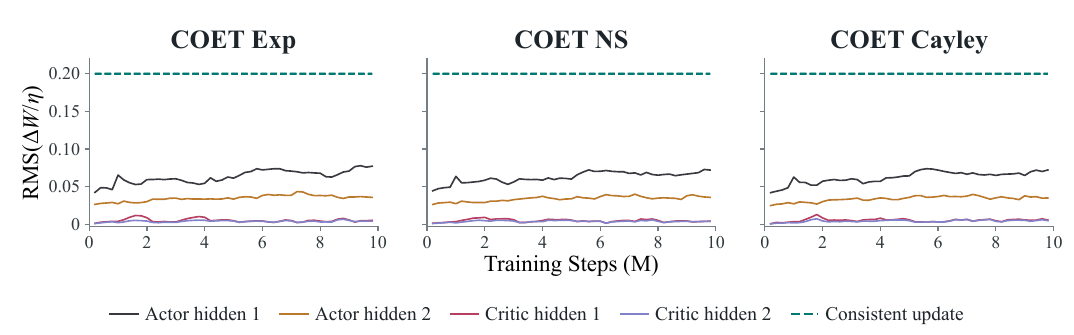}}
    \caption{Layerwise update magnitudes for the three COET variants on MetaWorld. The four solid lines show $\operatorname{RMS}(\Delta W/\eta)$ without consistent updates, one for each hidden layer of the actor and critic. The dashed line represents the four curves obtained with consistent updates, which overlap near $0.2$.}
\label{fig:consistent_update_COET_woRMS}
\end{figure*}

\medskip
\noindent\textbf{Cayley--Neumann approximation.} Let $X=A/2$. We truncate the Neumann series for $(I-X)^{-1}$ after $X^{p-1}$. Using the identity $(I-X)\sum_{j=0}^{p-1}X^j=I-X^p$, we obtain
\begin{equation}
\begin{aligned}
    C_p(A)&=(I+X)\sum_{j=0}^{p-1}X^j\\
          &=(I+X)(I-X)^{-1}(I-X^p)\\
          &=\Phi_{\mathrm{cay}}(A)(I-X^p).
\end{aligned}
\end{equation}
Since $\Phi_{\mathrm{cay}}(A)$ is orthogonal, the error is exactly
\begin{equation}
    E_{\mathrm{cay}}(A)
    =\lVert\Phi_{\mathrm{cay}}(A)X^p\rVert_2=\lVert X^p\rVert_2
     =\left(\frac{\rho}{2}\right)^{m+1}.
\end{equation}
The coefficient of $X^p$ is one in $C_p(A)$ and two in the series for $\Phi_{\mathrm{cay}}(A)$. Thus, although both polynomials have degree $p$, the Cayley--Neumann error starts at degree $p$ and the Taylor error at degree $p+1$.

\medskip
\noindent\textbf{Newton--Schulz approximation to the polar factor.} Let $U=\operatorname{polar}(I+A)$ and $Q_j=I+B_j$, where $B_j$ is the increment in Eq.~\eqref{eq:ns-increment}. In exact arithmetic, $Q_j$ satisfies Eq.~\eqref{eq:newton-schulz}. Let $D_j=I-U^\top Q_j$, so that $Q_j=U(I-D_j)$. Since $U$ is orthogonal, the error after $j$ iterations is
\begin{equation}
    E_j=\lVert Q_j-U\rVert_2=\lVert D_j\rVert_2.
\end{equation}
At initialization, $Q_0=I+A$. Since $A^\top=-A$, the polar decomposition gives
\begin{equation}
    D_0=I-U^\top Q_0=I-(I+A^\top A)^{1/2}.
\end{equation}
The eigenvalues of $A^\top A$ are nonnegative and the largest is $\rho^2$. Hence,
\begin{equation}
    E_0=\sqrt{1+\rho^2}-1=\tfrac12\rho^2+O(\rho^4).
\end{equation}

We next examine how one Newton--Schulz iteration changes this error. If $D_j$ is symmetric, then $Q_j^\top Q_j-I=(I-D_j)^2-I=D_j^2-2D_j$. Substituting $Q_j=U(I-D_j)$ into Eq.~\eqref{eq:newton-schulz} gives
\begin{equation}
    D_{j+1}=D_j+\tfrac12(I-D_j)(D_j^2-2D_j)=\tfrac32D_j^2-\tfrac12D_j^3.
\end{equation}
Since $D_0$ is symmetric, so is every $D_j$ by induction. Thus, $\lVert D_j^2\rVert_2=E_j^2$ and $\lVert D_j^3\rVert_2=E_j^3$. Applying the reverse triangle inequality gives
\begin{equation}\label{eq:ns-increment-error}
    \left|E_{j+1}-\tfrac32 E_j^2\right|\leq\tfrac12 E_j^3.
\end{equation}

Each iteration in Eq.~\eqref{eq:ns-increment} requires two matrix multiplications, one for $B_j^\top B_j$ and the other for $B_j(Q_j^\top Q_j-I)$. We can therefore perform $k=\lfloor m/2\rfloor$ iterations. For fixed $k$ and $\rho\to0$, Eq.~\eqref{eq:ns-increment-error} gives $E_{j+1}\sim\tfrac32 E_j^2$. Starting from $E_0\sim\rho^2/2$ and applying this relation $k$ times, we obtain
\begin{equation}
    E_{\mathrm{pol}}(A)=E_k\sim\frac{2}{3}\left(\frac{3\rho^2}{4}\right)^{2^k}.
\end{equation}
Thus, each iteration doubles the exponent of $\rho$, giving an error of order $\rho^{2^{k+1}}$ after $k$ iterations.

We can also use Eq.~\eqref{eq:ns-increment-error} to give a sufficient condition for convergence. Fix $A$ with $\rho<1$. Then $E_0=\sqrt{1+\rho^2}-1<1/2$, and whenever $E_j<1/2$, we have $E_{j+1}\leq 2E_j^2<1/2$. By induction,
\begin{equation}
    2E_k\leq (2E_0)^{2^k}\to0\qquad(k\to\infty).
\end{equation}
Hence, $I+B_k$ converges to $\operatorname{polar}(I+A)$ without initial normalization.

\section{Additional Experiments and Analysis}
\subsection{Further Analysis of Consistent Updates}\label{sec:further-analysis-consistent-update}

\noindent\textbf{Update magnitude.} To understand why COET performs substantially worse without consistent updates, we measure $\operatorname{RMS}(\Delta W/\eta)$ in each hidden layer of the actor and critic. As shown in Fig.~\ref{fig:consistent_update_COET_woRMS}, update magnitudes vary considerably across layers without consistent updates, particularly in the actor network. With consistent updates, $\operatorname{RMS}(\Delta W/\eta)$ remains close to the target value $c=0.2$ across all four hidden layers throughout training.

\begin{figure}[htbp]
    \centering
    \includegraphics[width=\linewidth]{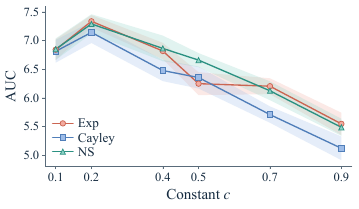}
\caption{AUC of COET Exp and COET NS on MetaWorld for different values of the constant $c$.}    \label{fig:ablation-c}
\end{figure}

\noindent\textbf{Consistent update constant $c$.} The constant $c$ controls the update magnitude of each hidden layer by setting the target value of $\operatorname{RMS}(\Delta W/\eta)$. As shown in Fig.~\ref{fig:ablation-c}, AUC increases as $c$ increases from $0.1$ to $0.2$ and reaches its maximum at $c=0.2$. Further increasing $c$ consistently leads to lower AUC.

\begin{figure}[htbp]
    \centering
    \includegraphics[width=\linewidth]{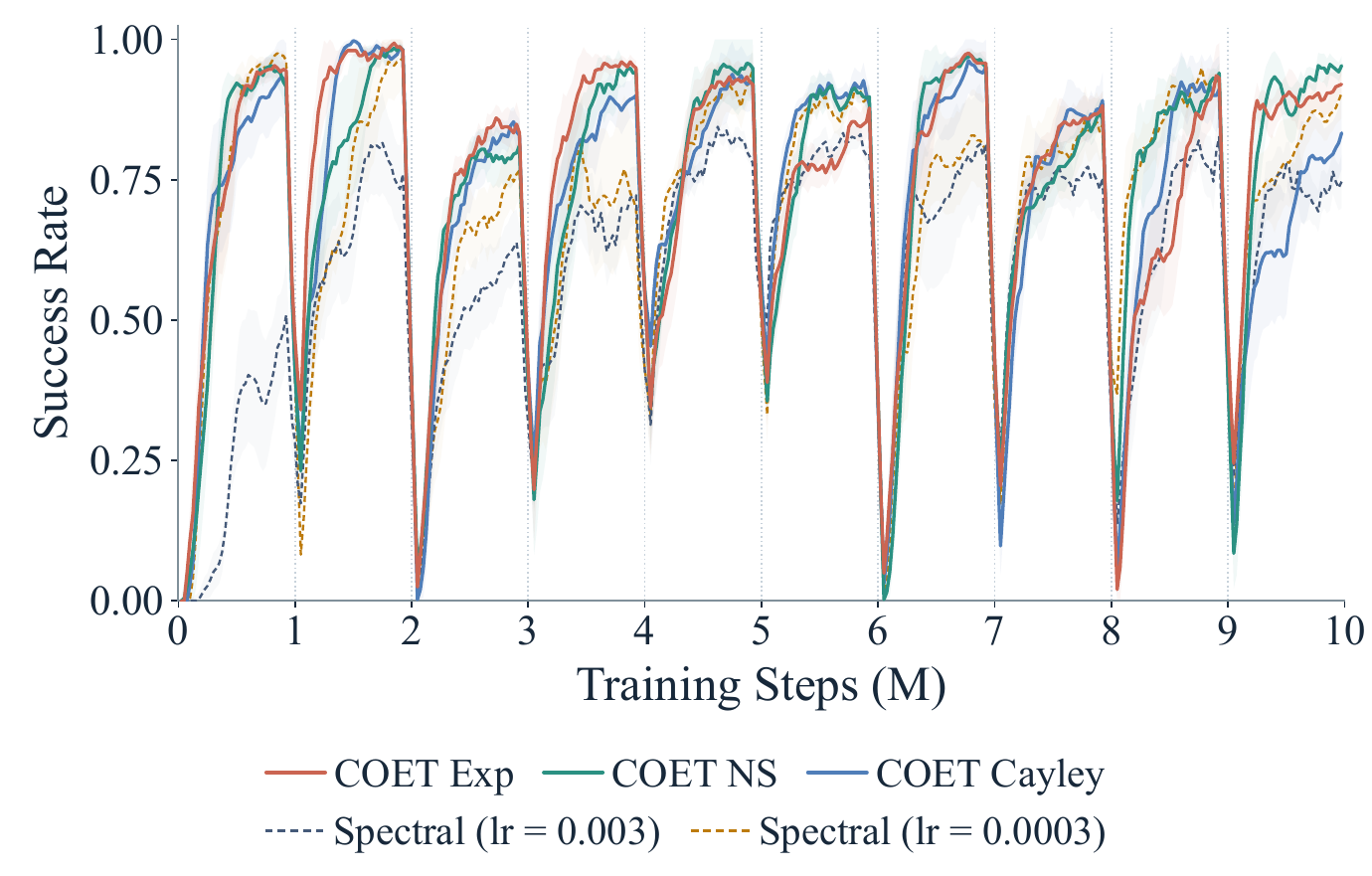}
\caption{Learning curves of COET and spectral
regularization on MetaWorld using the same learning
rate $\eta=3\times10^{-3}$.}
\label{fig:matched-lr}   \label{fig:ablation-lr}
\end{figure}

\noindent\textbf{Effect of the learning rate.} Among the baselines evaluated on MetaWorld, spectral regularization achieves the highest AUC both with and without consistent updates. Since COET uses a higher learning rate, we investigate whether spectral regularization would also benefit from the same learning rate. Specifically, with consistent updates enabled, we increase the learning rate of spectral regularization to match that of COET while keeping all other hyperparameters fixed. However, we find that the higher learning rate leads to a substantial drop in AUC.

\subsection{Comparison of Global and Layerwise RMS Scaling}\label{sec:comparison-global-layer-RMS} 
In Section~\ref{sec: update rule}, we incorporate consistent updates into COET by applying RMS scaling separately to each hidden layer. This layerwise scaling changes both the overall update magnitude and the relative update magnitudes across layers. To examine whether maintaining consistent update magnitudes across layers contributes to the performance gains of COET, we compare layerwise RMS scaling with global RMS scaling. The latter matches the overall first-order update magnitude of the former without enforcing a common update RMS across layers.

Following Eq.~\eqref{eqn:coet-rms-w.o.}, the weight update with global RMS scaling is given by
\begin{equation}\label{eqn:coet-global-rms}
\begin{aligned}
    W_{t+1}^{(l)}
    &=\Phi(-\eta\alpha_t^{\mathrm{global}}S_{L,t}^{(l)})
    W_t^{(l)}\Phi(-\eta\alpha_t^{\mathrm{global}}S_{R,t}^{(l)}),\\
    \alpha_t^{\mathrm{global}}
    &=\frac{c\sqrt{\sum_l n_l}}
    {\sqrt{\sum_l\lVert S_{L,t}^{(l)}W_t^{(l)}
    +W_t^{(l)}S_{R,t}^{(l)}\rVert_F^2}+\epsilon},
\end{aligned}
\end{equation}
where $n_l$ denotes the number of entries in $W_t^{(l)}$, and the summation runs over all hidden layers of the actor and critic.

\begin{figure}[htbp]
    \centering
    \includegraphics[width=\linewidth]{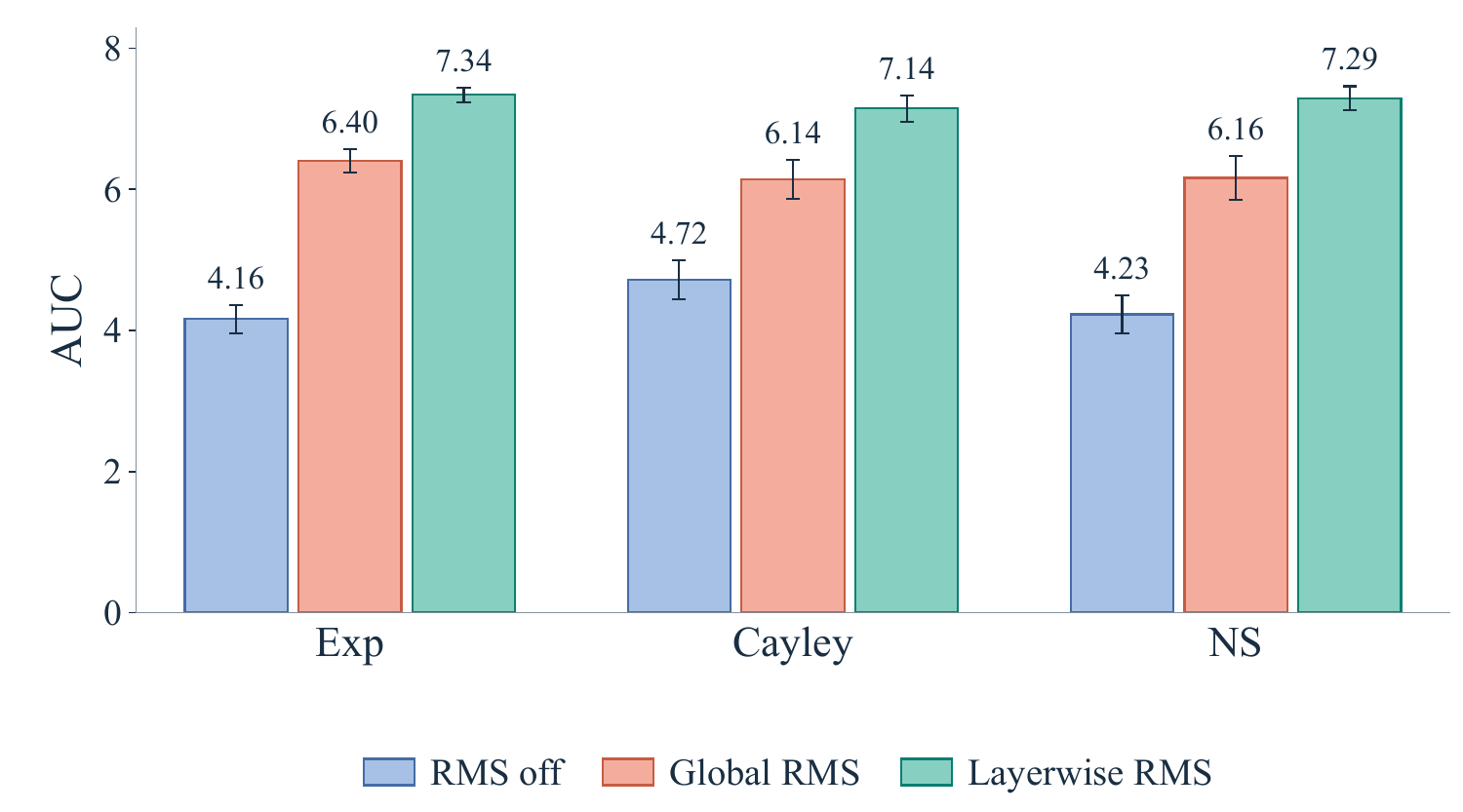}
    \caption{AUC of the three COET variants on MetaWorld without RMS scaling, with global RMS scaling, and with layerwise RMS scaling.}
   \label{fig:ablation-global-layerwise-rms}
\end{figure}

As shown in Fig.~\ref{fig:ablation-global-layerwise-rms}, global RMS scaling improves AUC over unscaled updates across all three COET variants on MetaWorld. Layerwise RMS scaling further improves AUC in every case, suggesting that COET benefits from both controlling the overall update magnitude and maintaining consistent update magnitudes across layers.

\subsection{Spectral Drift in COET}\label{sec:spectral-drift}

Theorem~\ref{thm:oet-spectrum} shows that COET preserves the singular values of each hidden weight matrix when $R$ and $P$ are orthogonal. In practice, we approximate both transformations at every update, so the singular values may change slightly from one step to the next. To see how these changes accumulate across tasks, we measure the spectral drift of each hidden layer in the actor and critic as
\begin{equation}
    \text{Spectral drift} =
    \frac{\sqrt{\sum_i \bigl(\sigma_i(W_t^{(s)})-\sigma_i(W_{\mathrm{init}})\bigr)^2}}
         {\lVert W_{\mathrm{init}}\rVert_F}
    \times 100\%.
\end{equation}

\begin{figure*}[htbp]
    \centering
    \includegraphics[width=\linewidth]{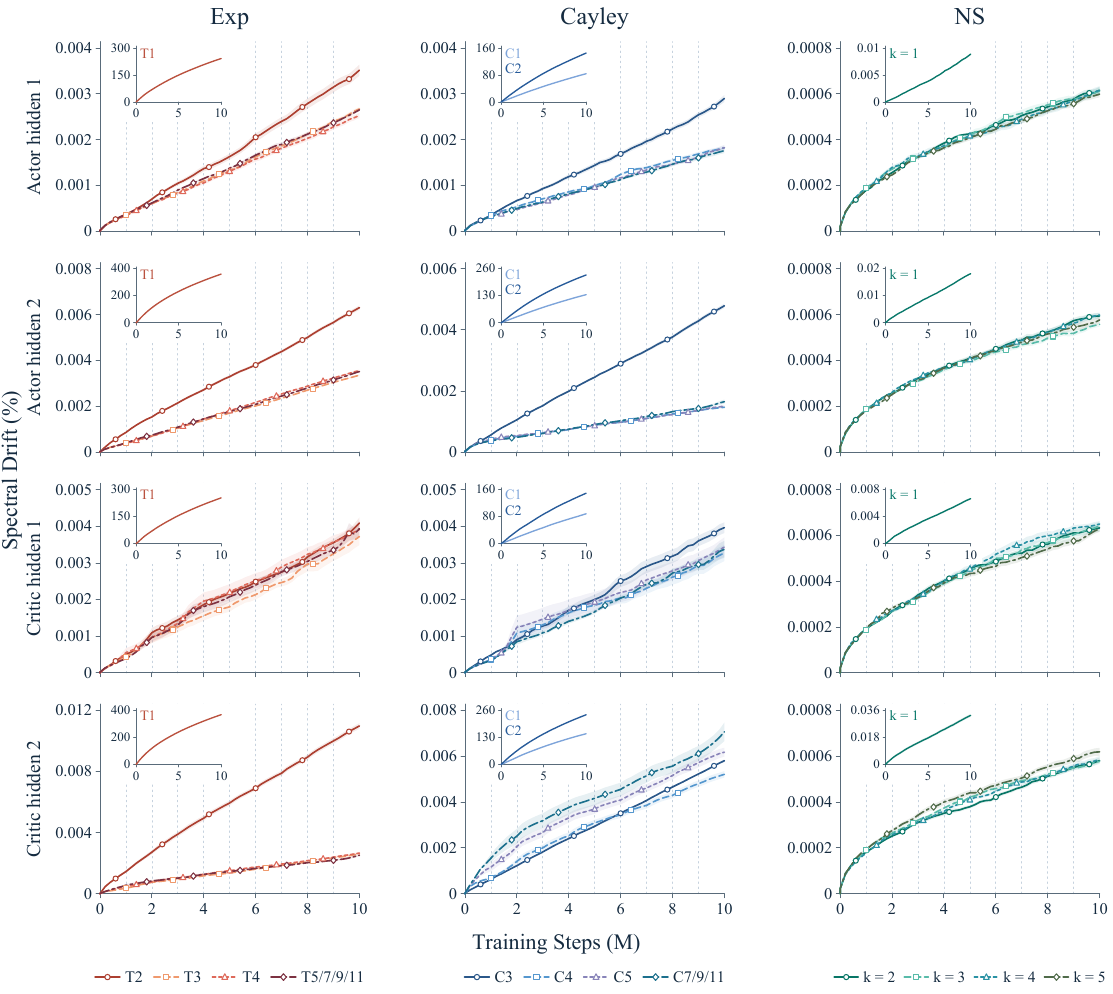}
    \caption{Spectral drift in the hidden layers of the actor and critic on MetaWorld. The insets show T1, C1, C2, and $k=1$ on separate vertical scales. We group polynomial degrees whose curves coincide at every recorded step. Lines show the mean across five task sequences with three seeds each. Shaded regions indicate one bootstrap standard error.}
    \label{fig:spectral_drift}
\end{figure*}

As shown in Fig.~\ref{fig:spectral_drift}, spectral drift gradually accumulates across tasks in all four hidden layers, even at higher approximation orders. Increasing the approximation order from T1 to T2 and from C2 to C3 reduces the mean spectral drift at the end of training by more than four orders of magnitude in every layer. However, further increasing the polynomial degree yields diminishing improvements in spectral preservation. In particular, the spectral drift curves coincide for T5, T7, T9, and T11, as well as for C7, C9, and C11. We observe a similar trend for Newton--Schulz, where two iterations suffice to keep the mean spectral drift below $0.001\%$ in all four layers throughout training, with little difference among configurations using two to five iterations.

\vfill

\end{document}